\documentclass[10pt,twocolumn,letterpaper]{article}

\usepackage[pagenumbers]{cvpr}

\definecolor{cvprblue}{rgb}{0.21,0.49,0.74}
\usepackage[pagebackref,breaklinks,colorlinks,allcolors=cvprblue]{hyperref}
\usepackage{orcidlink}

\title{A Label-Free Rule for Choosing Between Fixed, Shaped, and Adaptive Pseudo-Anomaly Sampling in 3D Anomaly Detection}

\author{Ali Balapour$^{1,2,3}$\,\orcidlink{0000-0002-4552-2094} \qquad
Faraz Hach$^{1,2,3}$\,\orcidlink{0000-0003-1143-0172}\thanks{Corresponding author: \texttt{faraz.hach@ubc.ca}.}\\[4pt]
{\normalsize $^{1}$University of British Columbia, Vancouver, V6T 1Z4 BC, Canada}\\
{\normalsize $^{2}$Vancouver Prostate Centre, M.H. Mohseni Institute of Urologic Sciences, Vancouver, V6H 3ZB BC, Canada}\\
{\normalsize $^{3}$Department of Urologic Sciences, The University of British Columbia, Vancouver, V5Z 1M9 BC, Canada}
}

\begin{document}
\maketitle
\begin{abstract}
In synthesis-based 3D anomaly detection, pseudo-anomalies provide the detector's only training examples of defects. Yet their parameters are drawn from distributions fixed before training, and whether these distributions should adapt to the detector remains unclear.
We propose PHT, a set of three label-free diagnostics (Predictability, Heterogeneity, and Transfer) that use the detector's competence (its point-level AUROC on synthetic defects during training) to decide whether each synthesis factor (severity, count, type, and location) should retain a fixed sampling distribution, be shaped before training, or be adapted during training.
Applied to two synthesizers and two detector families (offset prediction and per-point classification), PHT assigns no factor to run-level adaptation under its diagnostic criteria.
Direct tests are consistent with this verdict.  
No tested run-level severity-and-count controller demonstrated an improvement exceeding predefined margin over an open-loop replay of its seed-averaged trajectory, and a location controller did no better than one given shuffled feedback.
With offset prediction, competence follows similar trajectories across runs, leaving little run-specific variation for feedback to exploit.
We use labels from four development categories to select policy parameters, yielding the Open-Loop Anomaly Factory (OLAF).
With the same detector and training budget, OLAF improves point-level AUROC (P-AUROC) over default sampling by 2.8 points on the held-out Real3D-AD categories.
With a smaller backbone (23M versus 38M parameters in AF3AD's published configuration), OLAF achieves the highest P-AUROC among the compared published methods on both benchmarks.
It achieves 95.4\% on Anomaly-ShapeNet and 91.8\% on the Real3D-AD held-out categories, exceeding the next-best methods by 1.8 and 1.9 points, respectively.
\end{abstract}

\section{Introduction}
\label{sec:intro} 

Detecting and localizing defects on the surface of 3D objects is a core task in industrial inspection~\cite{MVTec3D,Real3DAD}.
Because anomalous samples are scarce and diverse, many methods adopt unsupervised 3D anomaly detection (U3DAD), in which only normal samples are available during training~\cite{3DAD_manufacturing_survey,uiad_survey}.
A common strategy is to synthesize pseudo-anomalies from normal data as surrogate supervision. 
PO3AD~\cite{PO3AD} displaces surface patches along their normals by a magnitude drawn from an empirically set range, and CASL~\cite{CASL} adopts the same synthesis.
R3D-AD~\cite{R3DAD} rotates, translates, bulges, and damages local patches.
AF3AD~\cite{AF3AD} provides a modular framework of parametric deformation presets, sampled uniformly, that improves PO3AD and R3D-AD.
In all of these methods, synthetic defects are the detector's only training examples of anomalies, and their size, number, shape, and location are sampled from distributions fixed before training.

While adapting synthesis settings to the detector is becoming more common in 2D anomaly detection~\cite{GLASS,PBAS,DBLP:conf/cikm/KimL24}, the applicability of this approach to 3D synthesis remains unclear.
Before building an adaptive synthesizer, three issues need to be examined.
First, we need to determine whether 
learning patterns across settings are consistent
across runs, such that a schedule fixed before training could match the performance achieved with feedback.
Second, we need to establish whether the detector learns some settings less effectively than others.
Third, we need to assess whether the label-free signal (a point-level AUROC on training samples) available to a controller reflects defects in general, or only the synthesizer's own settings.

Building on AF3AD's synthesis framework, we describe each synthesis configuration through four \emph{factors}, namely defect \emph{severity}, the \emph{count} of pseudo-anomalies per sample, their \emph{type}, and their \emph{location} on the object.
A \emph{setting} specifies a particular value of a factor.
During training, we record each sample's \textbf{competence}, defined as the point-level AUROC measuring how well detector distinguishes 
displaced from 
untouched points (Sec.~\ref{sec:competence}).
We introduce \textbf{P}redictability, \textbf{H}eterogeneity, and \textbf{T}ransfer (\textbf{PHT}), three label-free diagnostics that examine the training logs (Sec.~\ref{sec:diagnostics}).
For each factor, a decision rule fixed in advance maps the binary outcomes of P, H, and T to one of the three policies (Table~\ref{tab:rule}):
(i) \emph{Keep} leaves the factor fixed;
(ii) \emph{Shape} specifies a sampling distribution or schedule before training by re-weighting its settings or scheduling them over training; and
(iii) \emph{Adapt} changes the factor during training with a run-level feedback controller, which reads one training signal and sets the synthesis settings for whole batches.
The rationale is that feedback is most likely to outperform a replay of its average trajectory when the signal it reacts to differs meaningfully between runs.
PHT selects the policy classs, while four labeled development categories are used to determine its setting, such as the number of pseudo-anomalies per sample.
This selection requires labels because competence is measured on synthetic defects and can miss effects on real ones (Table~\ref{tab:location}).
The resulting configuration, which we call \textbf{O}pen-\textbf{L}oop \textbf{A}nomaly \textbf{F}actory (OLAF), is tested once on held-out categories (Sec.~\ref{sec:main}).

We apply PHT to two synthesizers, the preset-based framework of AF3AD and Norm-AS from PO3AD on four development categories of Real3D-AD~\cite{Real3DAD}.
We also evaluate two detector families, namely offset prediction and CASL's per-point classifier.
First, PHT finds that none of the evaluated factors requires run-level adaptation under its diagnostic criteria.
For AF3AD with offset prediction, type is the only factor assigned to \emph{shape}, through re-weighting its presets, while every other factor is kept. 
With Norm-AS and CASL, every factor is kept (Sec.~\ref{sec:hptres}, Table~\ref{tab:hpt}).
A direct test on seahorse supports  this finding. 
A controller that lowers severity as competence rises improves detection, but a fixed schedule that replays the controller's average trajectory performs similarly with both synthesizers (Sec.~\ref{sec:severity}; Supp.~Table~\ref{tab:feedback}).
With offset prediction, competence follows similar trajectories across runs, leaving little run-specific variation for the controller to exploit.
This parallels the finding of Wu et al.~\cite{wu2021curricula} that image classifiers learn examples in nearly the same order across runs.
Second, performance improves when synthesis provides defects the detector can learn within its training budget.
Three pseudo-anomalies per sample provide additional supervision without making the defects harder to learn, and retaining only the presets that the detector learns within its budget improves performance, whereas weighting toward the hardest presets hurts (Table~\ref{tab:static}).
Third, location illustrates why selecting policy can still require labels.
PHT keeps the location distribution fixed. 
A label-free monitor detects that placement shifts the detector's scores, but a controller driven by this monitor performs no better than one given shuffled feedback.
The best placement, however, differs between categories, so selecting it requires labels.

Our contributions are: 
\textbf{(1)} PHT, a set of three label-free diagnostics that use training logs and a rule fixed in advance to determine whether each synthesis factor should retain a fixed sampling distribution, be shaped before training, or be adapted during training; 
\textbf{(2)} Across two synthesizers and two detector families, PHT finds no factor requiring run-level adaptation under its diagnostic criteria, and no tested run-level controller outperforms its control (an open-loop replay, or shuffled feedback for location); and 
\textbf{(3)} OLAF, a configuration selected using four labeled development categories and guided by PHT's verdicts, comprising  three pseudo-anomalies per sample and seven of the eleven pseudo-anomaly types (presets).
With the same detector, OLAF improves P-AUROC over default sampling by 2.8 points on the held-out Real3D-AD categories.
Using a backbone with approximately 
39\% fewer parameters
than that of the published AF3AD configuration, OLAF achieves the highest P-AUROC among the compared published methods on both benchmarks (Tables~\ref{tab:confirm} and~\ref{tab:sota}).

\section{Related Work}

\subsection{Unsupervised 3D Anomaly Detection} %
3D anomaly detection aims to detect and localize geometric abnormalities in point clouds~\cite{3DAD_manufacturing_survey,uiad_survey}.
Memory-bank methods compare local features of test objects with those of normal training samples~\cite{BTF,M3DM,patchcore}. 
Reconstruction-based methods identify deviations from reconstructed normal geometry~\cite{R3DAD}.
Registration-based methods align test objects with normal templates~\cite{Reg2Inv}. 
Offset-prediction methods estimate the displacement of each point from the normal surface~\cite{PO3AD}.
Self-supervised point cloud encoders can also be fine-tuned to classify each point as normal or anomalous~\cite{CASL}.
Across several of these paradigms, a common strategy is to train on pseudo-anomalies, namely synthetic defects injected into normal point clouds to provide surrogate supervision~\cite{R3DAD,PO3AD,glfm,clip3d-ad,AF3AD,CASL}.

\subsection{Pseudo-Anomaly Synthesis} %
CLIP3D-AD~\cite{clip3d-ad} perturbs its inputs with noise. 
Patch-Gen in R3D-AD~\cite{R3DAD} rotates, translates, bulges, and damages local patches.
GLFM~\cite{glfm} stretches points along their normals. 
Norm-AS in PO3AD~\cite{PO3AD} displaces patches along surface normals, an approach also used by CASL~\cite{CASL} for fine-tuning.
AF3AD~\cite{AF3AD} provides a unified parametric framework for geometric deformations, with kernel-controlled falloff, anisotropy, directional gating, and normal or tangential displacement.
Synthesis4AD~\cite{Synthesis4AD} uses a multimodal large language model (MLLM) to translate product design information into synthesis instructions for scratches, cracks, bends, and free-form deformations.
PA3AD~\cite{PA3ADD} generates five types of physics-inspired pseudo-anomalies and samples their types using manually specified probabilities that favor bulges and concavities.
These methods differ in the defects they generate, but all fix their synthesis settings (severity, count, type, and placement) before training, through predefined distributions or, in Synthesis4AD, MLLM-generated instructions.
None responds to the detector's learning progress.

\subsection{Adaptive Synthesis and Curricula}
In 2D anomaly detection, CutPaste~\cite{CutPaste}, DRAEM~\cite{DRAEM}, NSA~\cite{NSA}, and SimpleNet~\cite{SimpleNet} have shown that the distribution of synthetic anomalies strongly influences what a detector learns.
RealNet~\cite{RealNet} generates anomalies with a diffusion model and controls their strength using a single user-set parameter.
Recent methods extend this idea by adapting synthesis to the detector.
GLASS~\cite{GLASS} guides feature-level synthetic anomalies through gradient ascent, while PBAS~\cite{PBAS} synthesizes them along a decision boundary learned and refined during training. 
Kim et al.~\cite{DBLP:conf/cikm/KimL24} instead jointly train perturbators with a discriminator to generate diverse, hard-to-distinguish anomalies.
To our knowledge, comparable detector-guided adaptation has not been explored in 3D anomaly detection.
The same choice between a fixed schedule and feedback appears in curriculum learning. 
A curriculum orders training data by a difficulty measure fixed before training~\cite{bengio2009curriculum}. 
By contrast, self-paced learning~\cite{kumar2010self} and automated curricula~\cite{graves2017automated} select data during training based on the model's own loss or learning progress.
Wu et al.~\cite{wu2021curricula} investigated when curricula improve performance in image classification.
They found that examples are learned in nearly the same order across runs, that curricula match random ordering, and that ordering by difficulty helps mainly when training time is short.

\section{Method}
\label{sec:method}

\begin{figure*}[t]
  \centering
  \includegraphics[width=\textwidth]{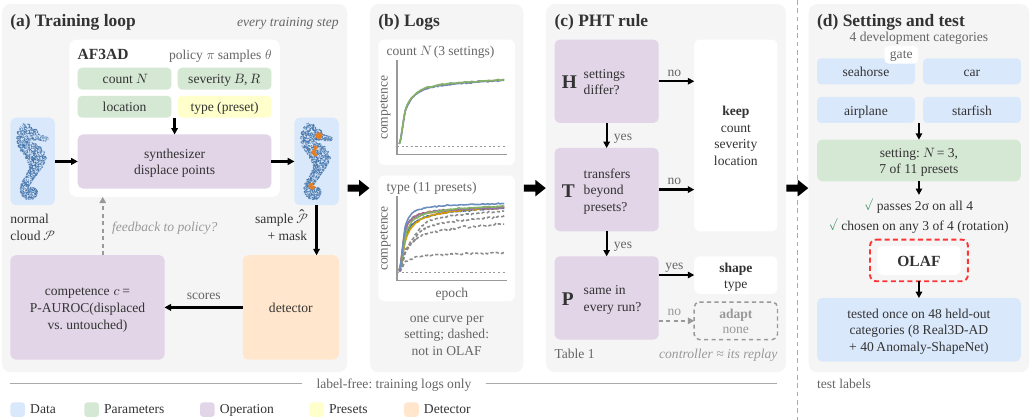}
  \caption{\textbf{Overview.} (a)~Synthesis factors; competence $c$ is the training P-AUROC of displaced vs.\ untouched points. (b)~Competence per setting (dashed: presets OLAF drops). (c)~PHT maps three questions to keep, shape or adapt (Table~\ref{tab:rule}). (d)~Development categories fix OLAF, tested once on 48 held-out categories.}
  \label{fig:overview}
\end{figure*}

For each synthesis factor, our protocol selects one of three policies, \emph{keep}, \emph{shape} or \emph{adapt} (Fig.~\ref{fig:overview}).
Supp.~Sec.~\ref{supp:formal} gives the formal definitions.

\subsection{Synthesis as a Policy over Four Factors}
\label{sec:factors}

A pseudo-anomaly synthesizer transforms a normal training point cloud $\mathcal P$ into a synthetic training sample $\hat{\mathcal P}$.
At training step $t$, a \emph{policy} $\pi_t$ samples the \emph{synthesis parameters} $\theta$, comprising the number of pseudo-anomalies $N$ and, for each anomaly, its displacement magnitude $B$, radius $R$, type (deformation preset), and location (the segment of $\mathcal P$ containing its center).
The synthesizer uses $\theta$ to deform $\mathcal P$, and the displaced points define the synthesis mask $\mathcal I\subset\hat{\mathcal P}$, which identifies the synthetic defects used to supervise the detector.
We organize synthesis into four \emph{factors}, namely count ($N$), severity ($B$ and $R$), type, and location.
A \emph{setting} is a particular choice for a factor, such as $N=3$ or a specific preset (defaults in Supp.~Table~\ref{tab:factors}).
AF3AD~\cite{AF3AD} exposes all four factors and provides eleven parametric presets.

Norm-AS from PO3AD~\cite{PO3AD} displaces points in a selected segment along the component-wise absolute values of their surface normals by a randomly sampled magnitude $\beta$, following the PO3AD implementation; it has no explicit type or radius parameter.
Our question is whether the synthesis policy $\pi_t$ should change in response to the detector's learning progress.

\subsection{A Label-free Signal: Competence}
\label{sec:competence}

Without test labels, we measure how well the detector's anomaly scores $a(\mathbf p)$, $\mathbf p \in \hat{\mathcal P}$, separate the displaced points of a training sample from the untouched ones:

\begin{equation}
c=\Pr\big[\,a(\mathbf p)>a(\mathbf p')\;\big|\;\mathbf p\in\mathcal I,\ \mathbf p'\in\hat{\mathcal P}\setminus\mathcal I\,
\big],
\label{eq:competence}
\end{equation}

where ties count as one half.
We call $c$ the \emph{competence} of the detector on a training sample; it is a point-level AUROC with the untouched points $\hat{\mathcal P}\setminus\mathcal I$ as the normal reference.
Computing $c$ requires only the synthesis mask and the scores from the training forward pass.
Because AUROC depends only on the ranking of scores, competence is invariant to strictly increasing transformations of the scores.
It has an expected value of 50\% at chance and reaches 100\% at perfect separation, providing a common scale for comparing synthesis settings of different severity.

During diagnostic runs, all factors are sampled at random, and we record each training sample's competence $c$ together with its factor settings.
These records provide learning curves grouped by the settings of each factor.
A feedback controller instead reads $\hat c_t$, an exponential moving average of competence computed over each training batch.

\subsection{PHT Diagnostics: Keep, Shape, or Adapt}
\label{sec:diagnostics}

To determine which policy each factor needs, we group the training samples from the diagnostic runs by their setting of that factor (e.g.\ by preset for type or by $N$ for count) and average competence within each group at the end of training. 
We then address three questions using thresholds fixed in advance.
Competence differences are expressed in percentage points.

\textbf{Heterogeneity.} We assess whether some settings are harder to learn than others. 
If all settings reach similar competence, there is little evidence that adapting or re-weighting the factor would improve learning. 
A factor is heterogeneous if the best and worst settings differ in competence by more than 5 points at the end of training and this gap has not halved since mid-training, suggesting that the disparity persists under the current training policy.

\textbf{Predictability.} We assess whether the pattern is consistent across runs. 
If settings remain difficult in the same way across seeds and categories, an open-loop schedule may reproduce the benefits of feedback without adapting to individual runs. 
A factor is predictable if two conditions hold. 
First, within every category, the competence of each setting must differ across seeds by less than 1 point on average. 
Second, across categories, the settings must follow the same pattern. 
For type, the preset rank correlation between every pair of categories must be at least $0.8$. 
For the other factors, the centered profiles (competence per setting minus the mean competence across settings) of every pair of categories must differ by less than 5 points (Table~\ref{tab:hpt}).

\textbf{Transfer.} We assess whether competence generalizes beyond the presets. 
For AF3AD, the diagnostic runs also include defects from a preset-free generator (10\% of training samples), which uses AF3AD's deformation model but samples every parameter randomly from its range rather than from a preset~\cite{AF3AD}. 
A factor passes the transfer check if competence on these defects differs by less than 5 points from competence on the presets; otherwise, the signal may not generalize beyond the presets. 
This tests transfer to an additional synthetic-defect distribution, not to real anomalies. 
Norm-AS has only one deformation, so we do not apply the transfer test.

\begin{table}[t]
\centering\small
\caption{\textbf{From diagnostics to policy}, fixed in advance. H: heterogeneous; P: predictable; T: transfers.}
\label{tab:rule}
\begin{tabular}{@{}cccl@{}}
\toprule
H & P & T & Policy \\
\midrule
no & -- & -- & keep \\
-- & -- & no & keep \\
yes & yes & yes & shape: a schedule or a re-weighting \\
yes & no & yes & adapt: a feedback controller \\
\bottomrule
\end{tabular}
\end{table}

\Cref{tab:rule} maps the diagnostic outcomes to a policy.
A factor is \emph{kept}, with a fixed sampling distribution throughout training, if its settings reach similar competence or if competence does not transfer.
In the latter case, competence may reflect how well the detector learns the presets rather than defects more generally, making it unreliable for guiding a schedule or controller.
A factor is \emph{shaped} before training if its settings differ in competence but follow consistent patterns across runs and the signal transfers.
A factor is \emph{adapted} during training if its settings differ in competence, the patterns vary across runs, and the signal transfers, making run-level feedback a candidate for improvement over a fixed schedule.
For a kept factor, competence provides no diagnostic basis for changing its distribution, although development labels may be used to select a different fixed setting, such as $N=3$.
For a shaped factor, competence supports re-weighting, while development labels determine the final setting.

\subsection{Policies and Protocol}
\label{sec:treatments}

\emph{Adapt} is implemented by a \emph{run-level controller}: a rule that, during training, reads a label-free signal from the current run and sets the synthesis parameters for whole batches, not individual samples.
Our severity controller uses a normalized severity $u_t\in[0,1]$, mapped linearly to magnitude and radius.
Here, $u_t=0$ gives the smallest $B$ and $R$, while $u_t=1$ gives the largest (Supp.~Sec.~\ref{supp:treatments}).
The controller sets $u_t=1-\hat c_t$. 
Because $\hat c_t$ starts near chance ($0.5$), $u_t$ starts near $0.5$, the mean of the default severity draws.
As competence increases towards 1, severity decreases towards 0.
In its original form, the controller also adjusts the count according to $\mathbb E[N_t]=1+3u_t$, using stochastic rounding.
The expected count ranges from one pseudo-anomaly at perfect separation ($u_t=0$) to 2.5 at chance ($u_t=0.5$).
For the severity controller, we construct an \emph{open-loop replay}, a fixed schedule that follows the controller's trajectory averaged across seeds, $\langle u_t\rangle$, without using competence feedback.
If a controller does not outperform its replay, the experiment provides no evidence that run-specific feedback adds value beyond the resulting schedule.
A label-free location controller adjusts placement using the detector's scores on normal training views; its control is the same controller given shuffled feedback.
Supp.~Sec.~\ref{supp:treatments} lists the policies tested for each factor.

\textbf{Protocol.}
PHT determines the \emph{kind} of policy from training logs alone.
The policy's \emph{setting}, such as $N=3$ or which presets to retain, is selected using the test labels of four development categories, because competence can miss effects on real defects (Table~\ref{tab:location}).
Unsupervised 3D anomaly detection provides no labeled validation split, so settings are selected once on four development categories and reused unchanged on all held-out categories, on a second dataset, and with a second detector.
Each policy is evaluated on the gate category or categories used during its development.
These are seahorse for severity, count, and type, and car and airplane for the location monitor.
In car and airplane, most real defect points lie on curved surfaces (Table~\ref{tab:location}).
A policy is adopted only if it improves P-AUROC over default sampling on its gate by more than twice the seed standard deviation of default sampling ($2\sigma$).
The severity controller must also outperform its own replay by the same margin, while the location controller 
follows a separate rule (Supp.~Sec.~\ref{supp:treatments}).
Because a single gate may favor a policy developed on that category, the final configuration must also improve P-AUROC over default sampling by more than $2\sigma$ on all four development categories.
OLAF, which uses $N=3$ and seven presets, passes this check.
The seven presets were selected using development-category test labels,  
and two post hoc checks support this choice.
Ranking presets by competence alone recovers the same seven (Supp.~Sec.~\ref{supp:treatments}), while repeating the selection with each development category left out always selects OLAF (Sec.~\ref{sec:count}).
The final configuration was then evaluated once, unchanged, on the held-out categories.

\subsection{Instantiation}
\label{sec:instantiation}

The PHT diagnostics require only point-level anomaly scores and the synthesis mask.
Our main detector is the offset-prediction detector of PO3AD~\cite{PO3AD}, also used by AF3AD~\cite{AF3AD}.
It predicts a 3D offset for each point, is trained with PO3AD's $L_1$ and cosine losses, and assigns each point an anomaly score equal to the $L_1$ norm of its predicted offset.
We measure the training budget in \emph{effective epochs}, where one effective epoch corresponds to one pass over the normal training clouds of a category.
Our detector uses a SpUNet18 backbone (approximately 23M parameters) and is trained for 128k effective epochs.
AF3AD's published configuration uses a MinkUNet34C backbone (approximately 38M parameters, 1.6$\times$ as many) and 150k effective epochs~\cite{AF3AD}.
As a second detector family, we instantiate the protocol with CASL~\cite{CASL}, a per-point classifier fine-tuned with cross-entropy on synthetic defects. 
We use its log-odds as anomaly scores.
For the diagnostic and feedback experiments, we train CASL's model in our pipeline.
For comparison with CASL's published results, we use its released code, pre-trained encoder, and training hyperparameters, replacing only its synthesis with OLAF and following its evaluation protocol.
For object-level detection, we sum point scores for offset prediction, as in AF3AD, and average the top 10\,\% of point scores for CASL, as in CASL.
Neither the PHT diagnostics nor the policy selection depends on object-level scores; they use point-level competence and P-AUROC, respectively.

\section{Results}

\subsection{Setup}
\label{sec:settings}
Real3D-AD~\cite{Real3DAD} contains 12 categories of high-resolution scans of real objects, with four normal training prototypes and approximately 100 single-view test scans per category.
Anomaly-ShapeNet~\cite{AnomalyShapeNet} contains 40 categories of ShapeNet objects with synthetic anomalies, each with four normal training samples.
Four Real3D-AD categories, seahorse, car, airplane, and starfish, serve as \emph{development} categories (Supp.~Table~\ref{tab:splits}).
We compute the PHT diagnostics from their training logs and use their test labels to select and evaluate the settings of each policy.
The remaining eight Real3D-AD categories and all 40 Anomaly-ShapeNet categories are \emph{held out} from policy development and setting selection.
Their test labels are used only for final evaluation and comparison with published methods.
P-AUROC is the primary metric for policy selection and comparison; we also report O-AUROC and P-AUPR.
All metrics are reported as percentages. 
Differences are computed between runs with the same seed and reported in percentage points with 90\% confidence intervals, the level that matches two one-sided equivalence tests at $\alpha=0.05$ (Supp.~Sec.~\ref{supp:equiv}).

\subsection{PHT Diagnostics}
\label{sec:hptres}

\textbf{Offset prediction.}
For AF3AD, type is the only factor assigned to \emph{shape} (Table~\ref{tab:hpt}).
Across its eleven presets, competence spans a range of 32 to 33 points at the end of training, with a consistent ordering across seeds and categories.
Count, magnitude $B$, radius $R$, and location are kept because their settings differ by less than 5 points in competence.
Every AF3AD factor passes the synthetic transfer check.
Competence on preset-free defects differs by at most 0.5 points from competence on the presets.
Under Norm-AS, competence reaches 96 to 99\% across all settings, with little variation between them, so every factor is kept.
\textbf{CASL.}
With CASL, PHT assigns every factor to \emph{keep}.
Count, magnitude, radius, and location show competence differences of at most 3.8 points across their settings.
Type is heterogeneous across all four development categories, with competence differences of 19.7 to 29.7 points.
However, its behavior is unpredictable, with a mean between-seed difference across presets reaching 1.6 points (threshold: 1 point) and preset rankings varying across categories (rank correlation as low as 0.07).
Despite this heterogeneity, type is kept because it fails the synthetic transfer check. 
On seahorse and starfish, competence on preset-free defects differs from that on the presets by 5.4 and 6.1 points, exceeding the 5-point threshold by 0.4 and 1.1 points, respectively.

\textbf{Robustness.}
With offset prediction, none of the tested individual changes to the diagnostic thresholds alters the policy verdicts (Supp.~Table~\ref{tab:robust}).
With CASL, only doubling the transfer threshold changes a verdict, moving type from \emph{keep} to \emph{adapt}.
This sensitivity reflects the relatively small margins by which CASL's type factor fails the transfer check.

\begin{table}[t]
  \centering
  \caption{\textbf{PHT verdicts on the four development categories} (competence at the end of training, two seeds; points). \emph{Spread}: best minus worst setting, range over categories. \emph{Heterog.\ on}: categories where the spread exceeds 5 and has not halved since mid-training (H). \emph{Seed gap}: mean difference between two seeds over settings, worst category (P requires $<$1). \emph{Category agreement}: part of P, see footnote.}
  \label{tab:hpt}
  \footnotesize
  \setlength{\tabcolsep}{3pt}
  \begin{tabular}{@{}lccccl@{}}
    \toprule
    Factor & Spread
      & \begin{tabular}[b]{@{}c@{}}Heterog.\\on\end{tabular}
      & \begin{tabular}[b]{@{}c@{}}Seed\\gap\end{tabular}
      & \begin{tabular}[b]{@{}c@{}}Category\\agreement$^{a}$\end{tabular}
      & Policy \\
    \midrule
    \multicolumn{6}{@{}l}{\textit{AF3AD, offset prediction}} \\
    \quad type          & 32.2--33.1 & 4 of 4 & 0.3 & $\rho \geq 0.94$ & shape \\
    \quad count         & \phantom{0}0.3--0.9\phantom{0} & 0 of 4 & 0.1 & 0.5 & keep \\
    \quad magnitude $B$ & \phantom{0}1.8--2.8\phantom{0} & 0 of 4 & 0.2 & 0.5 & keep \\
    \quad radius $R$    & \phantom{0}2.4--3.6\phantom{0} & 0 of 4 & 0.3 & 1.3 & keep \\
    \quad location      & \phantom{0}0.5--1.3\phantom{0} & 0 of 4 & 0.2 & 1.3 & keep \\
    \addlinespace
    \multicolumn{6}{@{}l}{\textit{Norm-AS, offset prediction}} \\
    \quad magnitude $\beta$ & \phantom{0}2.0--2.3\phantom{0} & 0 of 4 & 0.1 & 0.2 & keep \\
    \quad count             & \phantom{0}0.5--0.6\phantom{0} & 0 of 4 & 0.1 & 0.1 & keep \\
    \quad location          & \phantom{0}0.8--1.8\phantom{0} & 0 of 4 & 0.1 & 1.8 & keep \\
    \addlinespace
    \multicolumn{6}{@{}l}{\textit{AF3AD, CASL}} \\
    \quad type          & 19.7--29.7 & 4 of 4 & 1.6 & $\rho \geq 0.07$ & keep$^{\dagger}$ \\
    \quad count         & \phantom{0}2.3--3.8\phantom{0} & 0 of 4 & 0.6 & 1.1 & keep \\
    \quad magnitude $B$ & \phantom{0}1.9--2.6\phantom{0} & 0 of 4 & 0.9 & 1.0 & keep \\
    \quad radius $R$    & \phantom{0}1.2--3.4\phantom{0} & 0 of 4 & 0.8 & 2.5 & keep \\
    \quad location      & \phantom{0}0.6--3.4\phantom{0} & 0 of 4 & 0.9 & 3.5 & keep \\
    \bottomrule
  \end{tabular}

  \parbox{\columnwidth}{\scriptsize $^{a}$Type: lowest rank correlation of the preset order between two categories (P requires $\ge$0.8); other factors: largest difference between two categories' centered profiles (P requires $<$5). $^{\dagger}$Heterogeneous, but unpredictable and fails transfer.}
\end{table}

\subsection{Testing PHT's No-Adapt Verdict}
\label{sec:severity}

PHT assigns no factor to \emph{adapt}. 
If this verdict is correct, a feedback controller should not outperform a fixed replay of its own trajectory by the margin fixed in advance.
We test this with the severity controller, which in its original form adjusts both severity and count (Supp.~Table~\ref{tab:feedback}).
On seahorse, where the controller was developed, it improves P-AUROC over default sampling by 7.1 points across 20 seed pairs ($[6.2,8.0]$), while its replay achieves a similar gain.
The P-AUROC difference between the controller and its replay is $-0.3$ points ($[-1.0,+0.4]$), within the 3.4-point margin fixed in advance ($2\sigma$).
A retrospective equivalence test at this margin gives $p<0.001$ (two one-sided tests; Supp.~Sec.~\ref{supp:equiv}).
On seahorse with Norm-AS and with a larger backbone, and on car with CASL, the controller again improves over default sampling without exceeding its replay.
In the remaining configurations (AF3AD on car, airplane, and starfish; Norm-AS on car; CASL on seahorse), the controller does not improve upon default sampling by the required margin.
Feedback can also reduce performance, with the controller performing 1.1 points worse than its replay with AF3AD on car and 2.2 points worse with CASL on seahorse.
No tested controller exceeds its replay by the margin fixed in advance at any of the evaluated training budgets, ranging from 16k to 250k effective epochs.
Because curricula can be particularly useful when training time is short~\cite{wu2021curricula}, we also evaluate seahorse at 16k effective epochs, where default sampling remains near chance (52.0\%).
The controller improves P-AUROC by 4.9 points over default sampling, but its replay performs similarly 
(a difference of $+0.8$ points relative to replay, with a 90\% CI of $[-0.7,+2.3]$ across six seeds).

The controller has little run-specific variation to exploit.
Consistent with the predictability diagnostic, competence follows similar trajectories across runs.
With offset prediction, the between-seed standard deviation of competence is only 1.5 to 2.6\% of 
the range of competence during training.
With CASL, competence varies more across runs (5.7\% on seahorse and 8.7\% on car), yet the controller still does not outperform its replay.
The upper bounds of the 90\% confidence intervals for controller-minus-replay differences reach 4.1 points in comparisons with fewer seeds (three to six seeds), compared with 0.4 points on seahorse (20 seeds).

\subsection{Choosing Settings on Development Categories}
\label{sec:count}
We select the setting of each policy using P-AUROC on the development categories.

\textbf{Count and severity.}
On seahorse, adjusting the count accounts for much of the controller's improvement (Table~\ref{tab:static}).
A severity schedule with one pseudo-anomaly per sample improves P-AUROC by 3.2 points. 
Fixing the count at three with default severity improves P-AUROC by 7.0 points, while combining the severity and count schedules yields an improvement of 7.8 points.
Increasing the count provides more synthetic supervision without a corresponding reduction in competence, and a fixed count of three recovers most of the gain of the combined schedules.
On car, airplane, and starfish, fixing the count at three changes P-AUROC by $+2.3$, $+2.6$, and $-1.0$ points, respectively, all below the adoption margin.
Thus, $N=3$ passes the criterion only on seahorse, but is retained in OLAF because the combined configuration exceeds the margin on all four development categories (Sec.~\ref{sec:treatments}).
As a post hoc check, we repeat the selection four times, each time leaving out one development category.
Choosing among $N=3$, the seven presets and OLAF using only the other three categories always identifies OLAF, which improves P-AUROC on the left-out category by 5.7 to 15.8 points (Supp.~Table~\ref{tab:rotation}).

\textbf{Type.}
On seahorse, retaining only the seven presets that the detector learns more effectively within its training budget (bulge, dent, ridge, trench, flat spot, crater, and ripple) improves P-AUROC by 8.6 points, with gains across all three seeds.
The four excluded presets are shear~$u$, shear~$v$, micro-dimple field, and directional drag~\cite{AF3AD}.
In contrast, weighting the presets toward the hardest ones reduces P-AUROC by 2.2 points.
A random subset of seven presets yields smaller gains.
With the count fixed at $N=3$, OLAF outperforms this subset by 5.8 points on seahorse and 7.6 points on car, with an advantage on every seed (Supp.~Table~\ref{tab:random7}).
On car, airplane, and starfish, the seven presets improve P-AUROC by 1.9, 4.7, and 4.9 points, respectively (Supp.~Table~\ref{tab:rotation}).
Combining three pseudo-anomalies per sample with the seven presets yields a 15.8-point gain on seahorse, approximately equal to the sum of their individual gains.
On the other categories, the interaction varies (Supp.~Table~\ref{tab:interaction}).

\textbf{Location.}
PHT assigns location to \emph{keep} (Table~\ref{tab:hpt}), 
yet restricting pseudo-anomaly placement to the flattest third of the 64 segments, as ranked by planarity,
increases P-AUROC by 5.4 points on seahorse but reduces it by 2.2 to 2.8 points on the other three categories (Table~\ref{tab:location}).
O-AUROC increases on all four categories.
On car and airplane, most real defect points lie on curved surfaces.
For these categories, flat placement increases the anomaly scores of normal points on flat surfaces and decreases the scores of normal points on curved surfaces, consistent with the detector learning where synthetic defects are likely to appear.
A label-free monitor on normal training views detects this shift, but a controller driven by the monitor does not outperform the same controller with shuffled feedback (a difference of $-0.5$ points, with a 90\% CI of $[-1.6,+0.7]$ across 12 seed pairs).
The tested non-uniform placement policies yield mean P-AUROC gains of approximately one point, and none meets the adoption rule fixed in advance (Supp.~Sec.~\ref{supp:treatments}), so we retain uniform placement.
Thus, selecting a fixed placement distribution can require real-anomaly labels, even when PHT finds no diagnostic basis for run-level adaptation.

\begin{table}[t]
  \centering
  \caption{\textbf{Count, severity and type on seahorse} (offset prediction, three seeds; \%, difference from default in points). Default: $N{=}1$, 11 presets, default severity, uniform placement. Severity schedule: linear decay of $B,R$. Count schedule: $\mathbb E N$ from 2.5 to 1.}
  \label{tab:static}
  \footnotesize
  \setlength{\tabcolsep}{3pt}
  \resizebox{\columnwidth}{!}{%
  \begin{tabular}{@{}lccc@{}}
    \toprule
    Policy & P-AUROC & O-AUROC & P-AUPR \\
    \midrule
    default sampling                 & 72.9 & 67.3 & 21.8 \\
    \addlinespace
    \multicolumn{4}{@{}l}{\textit{count and severity}} \\
    \quad severity schedule ($N=1$)  & 76.1 ($+3.2$) & 69.7 ($+2.4$) & 21.4 ($-0.4$) \\
    \quad count schedule             & 76.8 ($+3.9$) & 70.8 ($+3.5$) & 28.6 ($+6.8$) \\
    \quad $N=3$ fixed                 & 79.9 ($+7.0$) & 75.7 ($+8.4$) & 30.3 ($+8.5$) \\
    \quad both schedules              & 80.6 ($+7.8$) & 71.2 ($+3.9$) & 26.0 ($+4.2$) \\
    \addlinespace
    \multicolumn{4}{@{}l}{\textit{type} ($N=1$)} \\
    \quad drop drag                   & 74.8 ($+2.0$) & 68.3 ($+1.0$) & 22.9 ($+1.1$) \\
    \quad seven presets               & 81.4 ($+8.6$) & 75.9 ($+8.6$) & 30.9 ($+9.1$) \\
    \quad difficulty weighting        & 70.7 ($-2.2$) & 66.8 ($-0.5$) & 17.7 ($-4.0$) \\
    \addlinespace
    $N=3$, seven presets (OLAF)       & 88.7 ($+15.8$) & 82.7 ($+15.4$) & 41.4 ($+19.7$) \\
    \bottomrule
  \end{tabular}}
\end{table}

\begin{table}[t]
\centering\footnotesize
\setlength{\tabcolsep}{3pt}
\caption{\textbf{Location} (three seeds; difference from uniform placement, points). Flattest third: the 21 flattest of the 64 segments, ranked by planarity. Bottom block: an earlier configuration.}
\label{tab:location}
\begin{tabular}{@{}lcccc@{}}
\toprule
 & seahorse & car & airplane & starfish \\
\midrule
real defect points on flattest third & 37\,\% & 8\,\% & 11\,\% & 39\,\% \\
\midrule
\multicolumn{5}{@{}l}{\emph{All pseudo-anomalies on the flattest third (default sampling)}} \\
\quad $\Delta$P-AUROC & $+5.4$ & $-2.6$ & $-2.2$ & $-2.8$ \\
\quad $\Delta$O-AUROC & $+7.0$ & $+6.6$ & $+2.5$ & $+1.3$ \\
\midrule
\multicolumn{5}{@{}l}{\emph{Location policies ($N{=}3$, seven presets, severity schedule), $\Delta$P-AUROC}} \\
\quad fixed mixture & $+2.7$ & $-1.3$ & $+2.0$ & $-0.3$ \\
\quad controller & $+2.5$ & $-0.3$ & $+1.1$ & $+0.4$ \\
\quad shuffled feedback & $+2.4$ & $-0.8$ & $+4.0$ & $-0.1$ \\
\bottomrule
\end{tabular}
\end{table}

\subsection{OLAF on Held-out Categories}
\label{sec:main}
With the same detector and training budget, OLAF improves P-AUROC over default sampling on 7 of 8 held-out Real3D-AD categories and 39 of 40 Anomaly-ShapeNet categories (Table~\ref{tab:confirm}).
The mean improvements are 2.8 and 13.5 percentage points, respectively. 
Both comparisons are statistically significant under the one-sided Wilcoxon signed-rank test over categories, fixed in advance, ($p=0.008$ and $p<0.0001$, respectively).
Larger gains tend to occur in categories where default sampling performs poorly.
Across categories, P-AUROC under default sampling is negatively rank-correlated with the improvement ($\rho=-0.79$ on held-out Real3D-AD and $\rho=-0.93$ on Anomaly-ShapeNet).
On Anomaly-ShapeNet, the median gain is 10.9 points, and nine categories with default P-AUROC below 65\% account for over half of the total gain.

\paragraph{Comparison with published results.}
This comparison is secondary because backbones, training budgets, and training data differ across papers.
It therefore demonstrates the performance OLAF achieves rather than isolating the effect of synthesis.
With approximately 39\% fewer backbone parameters and 15\% fewer effective epochs than AF3AD's published configuration, OLAF achieves the highest P-AUROC among the compared published methods on both benchmarks (Table~\ref{tab:sota}).
It achieves 95.4\% on Anomaly-ShapeNet and 91.8\% on the held-out Real3D-AD categories, exceeding the next-best methods by 1.8 and 1.9 points, respectively.
Its O-AUROC ranks third on Anomaly-ShapeNet, second on all Real3D-AD categories, and fifth on the held-out Real3D-AD categories (83.6\%, compared with 86.7\% for AF3AD's published configuration).
Only OLAF and AF3AD report three-seed variability, with standard deviations of 0.1 to 0.9 and 1.2 to 2.1 points, respectively.
Supp.~Tables~\ref{tab:olaf_r3d} and~\ref{tab:olaf_asn} report results for every category, and Supp.~Sec.~\ref{supp:qualitative} shows anomaly score maps, including failure cases.

\paragraph{OLAF with CASL.}
We evaluate OLAF using CASL's released code, replacing only its synthesis and following the original evaluation protocol (one run; Table~\ref{tab:casl}).
With OLAF, CASL achieves a P-AUROC of 92.4\% on Anomaly-ShapeNet and 92.2\% on the held-out Real3D-AD categories, compared with the published CASL results of 89.9\% on both.
On all 12 Real3D-AD categories, CASL's P-AUROC with OLAF remains similar to the published result (88.5\% vs.\ 88.2\%).
With OLAF, CASL's O-AUROC improves on Anomaly-ShapeNet (92.4\% vs.\ 88.7\%) but decreases on Real3D-AD (81.2\% vs.\ 82.3\%).

\begin{table}[t]
\centering\footnotesize
\setlength{\tabcolsep}{2pt}
\caption{\textbf{OLAF on held-out categories.} Gain over default sampling, same detector (three seeds), category mean, points. P/O: P-/O-AUROC; AP: P-AUPR; $p$: one-sided Wilcoxon signed-rank, fixed in advance.}
\label{tab:confirm}
\begin{tabular}{@{}lccccc@{}}
\toprule
 & \multicolumn{3}{c}{$\Delta$ (points)} & & \\
\cmidrule(lr){2-4}
Categories & P & O & AP & Improved & $p$ \\
\midrule
\multicolumn{6}{@{}l}{\emph{Real3D-AD}} \\
\quad development & $+8.7$ & $+10.2$ & $+12.3$ & 4 of 4 & -- \\
\quad held-out & $+2.8$ & $+3.1$ & $+4.4$ & 7 of 8 & 0.008 \\
Anomaly-ShapeNet & $+13.5$ & $+13.3$ & $+26.6$ & 39 of 40 & $<$0.0001 \\
\bottomrule
\end{tabular}
\end{table}

\begin{table}[t]
\centering\footnotesize
\setlength{\tabcolsep}{2pt}
\caption{\textbf{Comparison with published methods} (category mean, \%; O/P: O-/P-AUROC). Bold: best; underlined: second. $\pm$: std over three seeds of the category mean, where available.}
\label{tab:sota}
\resizebox{\columnwidth}{!}{%
\begin{tabular}{@{}lcccccc@{}}
\toprule
 & \multicolumn{2}{c}{Anomaly-} & \multicolumn{4}{c}{Real3D-AD} \\
 & \multicolumn{2}{c}{ShapeNet (40)} & \multicolumn{2}{c}{all (12)$^\ddagger$} & \multicolumn{2}{c}{held-out (8)} \\
\cmidrule(lr){2-3}\cmidrule(lr){4-5}\cmidrule(l){6-7}
Method & O & P & O & P & O & P \\
\midrule
BTF (FPFH)~\cite{BTF} & 52.8 & 62.8 & 60.3 & 73.3 & -- & -- \\
PatchCore (FPFH)~\cite{patchcore} & 56.8 & 58.0 & 59.3 & 68.2 & -- & -- \\
Reg3D-AD~\cite{Real3DAD} & 57.2 & 66.8 & 70.4 & 70.5 & -- & -- \\
Group3AD~\cite{Group3AD} & -- & -- & 75.1 & 73.5 & -- & -- \\
IMRNet~\cite{AnomalyShapeNet} & 65.9 & 64.9 & 72.5 & -- & -- & -- \\
ISMP~\cite{ISMP} & -- & 69.1 & 75.7 & 83.6 & -- & -- \\
R3D-AD~\cite{R3DAD} & 74.9 & -- & 73.4 & -- & -- & -- \\
PO3AD~\cite{PO3AD} & 83.9 & 89.9 & 76.6 & -- & -- & -- \\
Reg2Inv~\cite{Reg2Inv} & 86.0 & 88.2 & 78.1 & 87.9 & -- & -- \\
PASDF~\cite{PASDF} & 90.0 & 89.7 & 80.2 & 74.5 & 80.2 & 72.2 \\
CASL~\cite{CASL} & 88.7 & 89.9 & 82.3 & \underline{88.2} & 84.2 & \underline{89.9} \\
AARD~\cite{AARD} & \underline{93.1} & \underline{93.6} & 82.0 & 86.0 & 85.3 & 88.0 \\
Kang et al.~\cite{Kang2026} & 87.6 & 91.2 & 84.2 & 87.4 & \underline{85.4} & 88.9 \\
PA3AD~\cite{PA3ADD} & \textbf{93.3} & 93.1 & 78.9 & 83.9 & 78.3 & 84.8 \\
\midrule
PO3AD + AF3AD~\cite{AF3AD} & 91.5$\pm$2.1 & 92.5$\pm$1.6 & \textbf{85.2}$\pm$1.2 & 86.1$\pm$1.9 & \textbf{86.7} & 89.6 \\
PO3AD + OLAF (ours)$^\dagger$ & 92.8$\pm$0.4 & \textbf{95.4}$\pm$0.4 & \underline{84.5}$\pm$0.4 & \textbf{90.3}$\pm$0.1 & 83.6$\pm$0.9 & \textbf{91.8}$\pm$0.2 \\
\bottomrule
\end{tabular}}
\par\vspace{2pt}
\parbox{\columnwidth}{\scriptsize $^\ddagger$Includes the four development categories. $^\dagger$PO3AD's detector with a SpUNet18 backbone, 1.6$\times$ smaller than AF3AD's MinkUNet34C.}
\end{table}

\begin{table}[t]
  \centering
  \caption{\textbf{OLAF with CASL's detector}~\cite{CASL}. Same detector, code and evaluation; only synthesis differs (Norm-AS: published; OLAF: one run). Category mean, \%.}
  \label{tab:casl}
  \footnotesize
  \setlength{\tabcolsep}{4pt}
  \resizebox{\columnwidth}{!}{%
  \begin{tabular}{@{}lcccccc@{}}
    \toprule
    & \multicolumn{2}{c}{Anomaly-} & \multicolumn{4}{c}{Real3D-AD} \\
    & \multicolumn{2}{c}{ShapeNet (40)} & \multicolumn{2}{c}{all (12)} & \multicolumn{2}{c}{held-out (8)} \\
    \cmidrule(lr){2-3}\cmidrule(lr){4-5}\cmidrule(l){6-7}
    Synthesis & O & P & O & P & O & P \\
    \midrule
    Norm-AS (CASL's synthesis)~\cite{CASL} & 88.7 & 89.9 & \textbf{82.3} & 88.2 & \textbf{84.2} & 89.9 \\
    OLAF (ours)            & \textbf{92.4} & \textbf{92.4} & 81.2 & \textbf{88.5} & 84.1 & \textbf{92.2} \\
    \bottomrule
  \end{tabular}}
\end{table}

\section{Conclusion}
\label{sec:conclusion}
PHT assesses whether each pseudo-anomaly synthesis factor should adapt to the detector during training, using training logs without real anomaly labels.
Across two synthesizers and two detector families, PHT found no factor requiring run-level adaptation under its diagnostic criteria. 
None of the tested run-level controllers outperformed its control, which was an open-loop replay of the controller's own trajectory or, for location, shuffled feedback.
Instead, using three pseudo-anomalies per sample and seven of the eleven presets improves anomaly localization without run-level feedback.
The resulting configuration, OLAF, improves held-out P-AUROC over default sampling on both benchmarks and achieves the highest P-AUROC among the compared published methods on both.
PHT requires only point-level anomaly scores and the synthesis mask, allowing it to be applied to other synthesizers and detectors before a feedback controller is developed.

\paragraph{Limitations.}
PHT is label-free, but selecting the settings of a policy still requires labels from a few development categories. 
The severity, count, and type policies were initially developed on one of them, seahorse.
Our controllers adapt synthesis at the level of the training run.
We do not evaluate per-sample adaptation as in GLASS~\cite{GLASS}, which can require extra detector passes per sample.
Our finding about feedback therefore applies only to the tested run-level controllers.
PHT guides which kind of policy to try first, but it does not determine the setting. 
No factor received an \emph{adapt} verdict, so we could not evaluate whether feedback helps when PHT recommends it. 
We also did not test a controller for type.
With CASL, type is kept only because it fails the transfer check by 0.4 and 1.1 points.
Each category provides only four normal training clouds, we study two detector families, and most comparisons outside seahorse use three to six seeds. 
Given these constraints, small effects cannot be excluded.
Most comparisons use one training budget (128k effective epochs); default sampling may improve with longer training.
Finally, competence measures how well the detector separates synthetic defects from normal points, but it does not establish whether those defects resemble real anomalies.

\newpage

{
    \small
    \bibliographystyle{ieeenat_fullname}
    \bibliography{main}
}

\clearpage
\setcounter{page}{1}
\maketitlesupplementary

\section{Additional Tables}
\label{supp:tables}

Table~\ref{tab:factors} lists the default settings for the four synthesis factors (Sec.~\ref{sec:factors}).
Table~\ref{tab:splits} lists the role of every category (Sec.~\ref{sec:treatments}).
Table~\ref{tab:robust} reports the PHT verdicts when diagnostic thresholds are varied one at a time (Sec.~\ref{sec:hptres}).
Table~\ref{tab:feedback} compares the severity controller with default sampling and with its open-loop replay in every case we tested (Sec.~\ref{sec:severity}).
Table~\ref{tab:rotation} reports the results of repeating configuration selection with each development category left out in turn (Sec.~\ref{sec:treatments}).

\begin{table}[!hbt]
\centering\small
\caption{The four factors of synthesis and their defaults ($B$, $R$ and $\beta$ on fixed ranges; Sec.~\ref{supp:synth}). The diagnostics compare $N=1,2,3$, quartiles of each severity parameter, the 11 presets, and planarity terciles of the displaced points.}
\label{tab:factors}
\begin{tabular}{@{}lll@{}}
\toprule
Factor & AF3AD & Norm-AS \\
\midrule
Count $N$ & $1$ & $1$ \\
Severity & $B,R\sim\mathrm{Beta}(2,2)$ & $\beta\sim\mathcal U[0.06,0.12]$ \\
Type & 11 presets, uniform & -- \\
Location & 64 segments, uniform & 64 segments, uniform \\
\bottomrule
\end{tabular}
\end{table}

\begin{table}[!htb]
  \centering
    \caption{\textbf{Category roles.} Development categories informed the design through their test labels; no setting was chosen on the test labels of held-out categories. Diagnostic runs use training logs only (columns: offset prediction; with CASL, the four development categories).}
\label{tab:splits}
  \footnotesize
  \setlength{\tabcolsep}{5pt}
  \begin{tabular}{@{}llcc@{}}
    \toprule
    & & \multicolumn{2}{c}{Diagnostics} \\
    \cmidrule(l){3-4}
    Category & Gate for & AF3AD & Norm-AS \\
    \midrule
    \multicolumn{4}{@{}l}{\textit{Development}} \\
    \quad seahorse            & severity, count, type & \checkmark & \checkmark \\
    \quad car                 & location monitor      & \checkmark & \checkmark \\
    \quad airplane            & location monitor      & \checkmark & \checkmark \\
    \quad starfish            & --                    & \checkmark & \checkmark \\
    \addlinespace
    \multicolumn{4}{@{}l}{\textit{Held-out}} \\
    \quad 8 other Real3D-AD   & --                    & --         & --         \\
    \quad 40 Anomaly-ShapeNet & --                    & --         & --         \\
    \bottomrule
  \end{tabular}
\end{table}

\begin{table}[t]
  \centering
  \caption{\textbf{Robustness of the verdicts} when one choice of the diagnostics changes. K: keep; S: shape; A: adapt; --: no transfer test. $\tau_H$: spread threshold (5 points); $\tau_D$: seed-gap threshold (1 point); $\tau_\rho$: rank-correlation threshold for type (0.8); $\tau_T$: transfer threshold (5 points). $^{*}$Radius heterogeneous on three of four categories, magnitude on two. $^{\S}\tau_H$, $\tau_D$ and the profile threshold doubled, the profile threshold halved, $\tau_\rho=0.4$, the halving ratio 0.25 or 1.0, and, with offset prediction, both windows halved or doubled.}
  \label{tab:robust}
  \footnotesize
  \setlength{\tabcolsep}{3pt}
  \resizebox{\columnwidth}{!}{%
  \begin{tabular}{@{}lccccc@{}}
    \toprule
    & \multicolumn{2}{c}{AF3AD, offset pred.} & Norm-AS, offset pred. & \multicolumn{2}{c}{AF3AD, CASL} \\
    \cmidrule(lr){2-3}\cmidrule(lr){4-4}\cmidrule(l){5-6}
    Change & type & others & all & type & others \\
    \midrule
    none (as fixed in advance)   & S & K & K & K & K \\
    $\tau_H$ halved     & S & K$^{*}$ & K & K & K \\
    $\tau_D$ halved     & S & K & K & K & K \\
    $\tau_\rho=0.9$     & S & K & K & K & K \\
    $\tau_T$ halved     & S & K & -- & K & K \\
    $\tau_T$ doubled    & S & K & -- & A & K \\
    every other change$^{\S}$ & S & K & K & K & K \\
    three of four categories  & S & K & K & K & K \\
    \bottomrule
  \end{tabular}}
\end{table}

\begin{table*}[t]
  \centering
  \caption{\textbf{Feedback \vs its own replay.} Final P-AUROC (\%) of default sampling, the severity controller and its open-loop replay; differences in points with 90\,\% intervals. Rule fixed in advance: the controller must beat default sampling by $2\sigma$ ($\sigma$: seed standard deviation of default sampling), then its replay by $2\sigma$. \emph{No gain}: it does not beat default sampling. \emph{Gain, schedule suffices}: it does, but its replay does as well.}
  \label{tab:feedback}
  \footnotesize
  \setlength{\tabcolsep}{5pt}
  \begin{tabular}{@{}lccccr@{\hspace{3pt}}lr@{\hspace{3pt}}ll@{}}
    \toprule
    Category (seeds) & $2\sigma$ & Default & Controller & Replay
      & \multicolumn{2}{c}{Controller $-$ default}
      & \multicolumn{2}{c}{Controller $-$ replay}
      & Verdict \\
    \midrule
    \multicolumn{10}{@{}l}{\textit{AF3AD, offset prediction} (SpUNet18, 128k effective epochs)} \\
    \quad seahorse (20) & 3.4 & 71.8 & 78.9 & 79.2 & $+7.1$ & $[+6.2, +8.0]$ & $-0.3$ & $[-1.0, +0.4]$ & gain, schedule suffices \\
    \quad car (3)       & 3.5 & 78.4 & 76.7 & 77.9 & $-1.7$ & $[-6.3, +3.0]$ & $-1.1$ & $[-1.7, -0.5]$ & no gain \\
    \quad airplane (3)  & 4.0 & 80.2 & 82.2 & 80.9 & $+2.1$ & $[-3.1, +7.2]$ & $+1.3$ & $[-1.5, +4.1]$ & no gain \\
    \quad starfish (3)  & 2.1 & 81.1 & 79.0 & 79.6 & $-2.0$ & $[-3.2, -0.9]$ & $-0.5$ & $[-2.8, +1.8]$ & no gain \\
    \addlinespace
    \multicolumn{10}{@{}l}{\textit{Norm-AS, offset prediction} (SpUNet18, 128k effective epochs)} \\
    \quad seahorse (3)  & 3.4 & 70.4 & 78.0 & 77.6 & $+7.6$ & $[+4.0, +11.1]$ & $+0.4$ & $[-1.1, +1.9]$ & gain, schedule suffices \\
    \quad car (3)       & 6.7 & 76.8 & 79.7 & 80.3 & $+2.9$ & $[+1.1, +4.8]$  & $-0.6$ & $[-5.2, +3.9]$ & no gain \\
    \addlinespace
    \multicolumn{10}{@{}l}{\textit{AF3AD, offset prediction} (MinkUNet34C, 250k effective epochs)} \\
    \quad seahorse (3)  & 1.0 & 80.3 & 83.9 & 84.4 & $+3.6$ & $[+1.6, +5.7]$ & $-0.5$ & $[-3.2, +2.2]$ & gain, schedule suffices \\
    \addlinespace
    \multicolumn{10}{@{}l}{\textit{AF3AD, offset prediction} (MinkUNet34C, 128k effective epochs)} \\
    \quad seahorse (6)  & 2.7 & 73.1 & 77.2 & 77.9 & $+4.1$ & $[+2.4, +5.8]$ & $-0.7$ & $[-2.2, +0.9]$ & gain, schedule suffices \\
    \addlinespace
    \multicolumn{10}{@{}l}{\textit{AF3AD, offset prediction} (SpUNet18, 16k effective epochs)} \\
    \quad seahorse (6)  & 3.3 & 52.0 & 56.9 & 56.1 & $+4.9$ & $[+3.1, +6.6]$ & $+0.8$ & $[-0.7, +2.3]$ & gain, schedule suffices \\
    \addlinespace
    \multicolumn{10}{@{}l}{\textit{AF3AD, CASL} (per-point classification)} \\
    \quad seahorse (3)  & 1.1 & 77.8 & 76.1 & 78.3 & $-1.7$ & $[-4.7, +1.3]$ & $-2.2$ & $[-3.0, -1.5]$ & no gain \\
    \quad car (6)       & 2.9 & 85.4 & 89.9 & 89.9 & $+4.4$ & $[+2.4, +6.5]$ & $-0.0$ & $[-1.5, +1.4]$ & gain, schedule suffices \\
    \bottomrule
  \end{tabular}
\end{table*}

\begin{table}[t]
  \centering
  \caption{\textbf{Rotation of the development choice} (post hoc check; AF3AD, offset prediction, three seeds; mean seed-paired difference from default sampling in P-AUROC, in points). Top: gain of each candidate on each development category. Bottom: each fold selects the candidate with the highest mean gain on the other three categories and reports its gain on the left-out one. These runs are independent of those in Table~\ref{tab:confirm}.}
  \label{tab:rotation}
  \footnotesize
  \setlength{\tabcolsep}{4pt}
  \begin{tabular}{@{}lcccc@{}}
    \toprule
    Candidate & seahorse & car & airplane & starfish \\
    \midrule
    $N=3$         & $+7.0$  & $+2.3$ & $+2.6$ & $-1.0$ \\
    seven presets & $+8.6$  & $+1.9$ & $+4.7$ & $+4.9$ \\
    OLAF          & $+15.8$ & $+8.1$ & $+6.4$ & $+5.7$ \\
    \bottomrule
  \end{tabular}

  \vspace{6pt}
  \begin{tabular}{@{}lccc@{}}
    \toprule
    Left out & Selected & Gain on the other three & Gain on the left-out \\
    \midrule
    seahorse & OLAF & $+6.7$  & $+15.8$ \\
    car      & OLAF & $+9.3$  & $+8.1$ \\
    airplane & OLAF & $+9.9$  & $+6.4$ \\
    starfish & OLAF & $+10.1$ & $+5.7$ \\
    \bottomrule
  \end{tabular}
\end{table}

\section{Per-category Results}
\label{supp:percat}
Tables~\ref{tab:olaf_r3d} and~\ref{tab:olaf_asn} report P-AUROC, P-AUPR, O-AUROC, and O-AUPR for OLAF and default sampling in each category, using the same detector.
We report each metric as the mean $\pm$ standard deviation across three seeds.

\begin{table*}[t]
  \centering\footnotesize
  \setlength{\tabcolsep}{3pt}
  \caption{\textbf{Every Real3D-AD category}: default sampling and OLAF with the same detector (mean $\pm$ standard deviation over three seeds, \%). O-AUROC and O-AUPR aggregate point scores per object by their sum, as in AF3AD. Mean rows: standard deviation over seeds of the category mean. $^*$Development category.}
  \label{tab:olaf_r3d}
  \begin{tabular}{@{}lcccccccc@{}}
    \toprule
    & \multicolumn{2}{c}{P-AUROC} & \multicolumn{2}{c}{P-AUPR} & \multicolumn{2}{c}{O-AUROC} & \multicolumn{2}{c}{O-AUPR} \\
    \cmidrule(lr){2-3}\cmidrule(lr){4-5}\cmidrule(lr){6-7}\cmidrule(l){8-9}
    Category & Default & OLAF & Default & OLAF & Default & OLAF & Default & OLAF \\
    \midrule
    seahorse$^*$ & 72.5$\pm$2.4 & 90.4$\pm$1.2 & 21.5$\pm$3.7 & 53.2$\pm$2.1 & 69.5$\pm$3.1 & 89.3$\pm$3.4 & 75.3$\pm$4.5 & 92.6$\pm$2.5 \\
    car$^*$ & 78.9$\pm$0.4 & 85.8$\pm$1.8 & 21.6$\pm$0.3 & 32.1$\pm$3.7 & 72.2$\pm$2.1 & 78.8$\pm$2.7 & 76.3$\pm$2.3 & 83.6$\pm$2.6 \\
    airplane$^*$ & 81.9$\pm$3.3 & 85.7$\pm$0.8 & 23.0$\pm$5.3 & 20.6$\pm$4.2 & 86.8$\pm$2.2 & 92.9$\pm$1.0 & 86.8$\pm$3.2 & 93.7$\pm$0.3 \\
    starfish$^*$ & 81.0$\pm$0.4 & 87.3$\pm$1.0 & 31.6$\pm$1.4 & 40.9$\pm$3.9 & 75.7$\pm$0.6 & 83.9$\pm$0.5 & 80.5$\pm$0.5 & 88.3$\pm$0.7 \\
    candybar & 92.6$\pm$0.2 & 95.0$\pm$0.7 & 41.5$\pm$3.2 & 53.8$\pm$1.7 & 85.6$\pm$2.1 & 90.8$\pm$0.9 & 89.4$\pm$1.3 & 93.4$\pm$0.9 \\
    chicken & 73.2$\pm$0.7 & 80.1$\pm$1.2 & 12.8$\pm$2.1 & 26.0$\pm$3.1 & 75.0$\pm$3.3 & 87.6$\pm$3.9 & 75.2$\pm$2.7 & 86.6$\pm$4.1 \\
    diamond & 98.2$\pm$0.4 & 98.9$\pm$0.2 & 79.1$\pm$2.6 & 80.8$\pm$1.5 & 99.3$\pm$0.4 & 99.9$\pm$0.1 & 99.5$\pm$0.3 & 99.9$\pm$0.1 \\
    duck & 89.0$\pm$1.8 & 92.9$\pm$0.9 & 36.8$\pm$8.0 & 47.6$\pm$1.0 & 69.1$\pm$7.8 & 73.4$\pm$2.7 & 67.2$\pm$6.7 & 73.1$\pm$0.7 \\
    fish & 97.1$\pm$0.3 & 98.1$\pm$0.2 & 76.0$\pm$1.2 & 76.8$\pm$1.7 & 93.5$\pm$1.3 & 96.5$\pm$1.6 & 95.4$\pm$1.2 & 97.2$\pm$1.1 \\
    gemstone & 83.2$\pm$0.3 & 89.3$\pm$0.8 & 4.3$\pm$0.4 & 8.3$\pm$2.6 & 59.0$\pm$2.3 & 67.6$\pm$1.0 & 55.0$\pm$0.7 & 59.6$\pm$0.3 \\
    shell & 81.3$\pm$1.9 & 83.4$\pm$0.7 & 28.2$\pm$3.0 & 21.4$\pm$5.4 & 71.8$\pm$7.5 & 62.1$\pm$4.4 & 69.5$\pm$8.0 & 64.7$\pm$8.2 \\
    toffees & 97.0$\pm$0.3 & 96.6$\pm$0.5 & 74.9$\pm$0.5 & 74.5$\pm$3.4 & 90.6$\pm$2.2 & 90.7$\pm$0.6 & 93.9$\pm$1.1 & 94.0$\pm$0.6 \\
    \midrule
    mean, all (12) & 85.5$\pm$0.4 & 90.3$\pm$0.1 & 37.6$\pm$1.0 & 44.7$\pm$1.2 & 79.0$\pm$1.5 & 84.5$\pm$0.4 & 80.3$\pm$1.5 & 85.6$\pm$0.6 \\
    mean, held-out (8) & 89.0$\pm$0.6 & 91.8$\pm$0.2 & 44.2$\pm$1.2 & 48.6$\pm$1.2 & 80.5$\pm$1.9 & 83.6$\pm$0.9 & 80.6$\pm$1.7 & 83.6$\pm$0.9 \\
    \bottomrule
  \end{tabular}
\end{table*}

\begin{table*}[t]
  \centering\scriptsize
  \setlength{\tabcolsep}{3pt}
  \caption{\textbf{Every Anomaly-ShapeNet category}: default sampling and OLAF with the same detector (mean $\pm$ standard deviation over three seeds, \%). O-AUROC and O-AUPR aggregate point scores per object by their sum. Mean row: standard deviation over seeds of the category mean. All 40 categories are held out.}
  \label{tab:olaf_asn}
  \begin{tabular}{@{}lcccccccc@{}}
    \toprule
    & \multicolumn{2}{c}{P-AUROC} & \multicolumn{2}{c}{P-AUPR} & \multicolumn{2}{c}{O-AUROC} & \multicolumn{2}{c}{O-AUPR} \\
    \cmidrule(lr){2-3}\cmidrule(lr){4-5}\cmidrule(lr){6-7}\cmidrule(l){8-9}
    Category & Default & OLAF & Default & OLAF & Default & OLAF & Default & OLAF \\
    \midrule
    ashtray0 & 69.6$\pm$6.6 & 96.0$\pm$0.3 & 24.1$\pm$4.5 & 66.3$\pm$4.6 & 87.8$\pm$8.4 & 100.0$\pm$0.0 & 87.1$\pm$3.2 & 100.0$\pm$0.0 \\
    bag0 & 86.4$\pm$4.2 & 97.6$\pm$0.4 & 46.1$\pm$7.6 & 71.3$\pm$5.9 & 71.6$\pm$3.2 & 92.4$\pm$3.4 & 73.2$\pm$2.4 & 92.6$\pm$4.3 \\
    bottle0 & 98.9$\pm$0.3 & 99.2$\pm$0.4 & 84.5$\pm$3.5 & 85.9$\pm$1.9 & 97.9$\pm$1.5 & 98.9$\pm$1.2 & 97.6$\pm$1.9 & 98.7$\pm$1.4 \\
    bottle1 & 92.3$\pm$0.7 & 93.7$\pm$1.4 & 42.7$\pm$6.9 & 33.2$\pm$9.5 & 99.9$\pm$0.2 & 100.0$\pm$0.0 & 99.9$\pm$0.2 & 100.0$\pm$0.0 \\
    bottle3 & 88.3$\pm$2.4 & 87.3$\pm$2.1 & 9.0$\pm$6.6 & 3.8$\pm$0.6 & 95.9$\pm$2.5 & 99.7$\pm$0.5 & 97.6$\pm$1.5 & 99.8$\pm$0.4 \\
    bowl0 & 61.8$\pm$3.4 & 98.4$\pm$0.4 & 6.1$\pm$1.7 & 84.1$\pm$3.6 & 57.3$\pm$6.7 & 100.0$\pm$0.0 & 65.7$\pm$7.7 & 100.0$\pm$0.0 \\
    bowl1 & 78.8$\pm$2.5 & 95.4$\pm$1.4 & 36.4$\pm$4.5 & 74.5$\pm$1.0 & 65.1$\pm$3.2 & 89.9$\pm$0.9 & 74.4$\pm$2.1 & 93.6$\pm$0.4 \\
    bowl2 & 55.9$\pm$6.5 & 98.2$\pm$0.3 & 1.9$\pm$1.8 & 87.2$\pm$0.8 & 56.8$\pm$2.7 & 89.6$\pm$1.0 & 61.4$\pm$6.1 & 93.5$\pm$1.0 \\
    bowl3 & 95.1$\pm$3.9 & 96.8$\pm$0.4 & 58.9$\pm$8.6 & 76.5$\pm$2.3 & 95.9$\pm$5.5 & 96.3$\pm$2.3 & 97.1$\pm$4.0 & 97.9$\pm$1.2 \\
    bowl4 & 83.6$\pm$1.0 & 98.5$\pm$0.6 & 46.4$\pm$3.4 & 87.2$\pm$0.6 & 81.4$\pm$2.8 & 95.8$\pm$0.9 & 86.4$\pm$0.7 & 97.5$\pm$0.3 \\
    bowl5 & 56.2$\pm$3.9 & 98.6$\pm$0.3 & 1.6$\pm$0.8 & 85.2$\pm$1.6 & 65.4$\pm$2.3 & 96.1$\pm$0.4 & 68.6$\pm$5.6 & 97.3$\pm$0.3 \\
    bucket0 & 61.8$\pm$2.0 & 76.1$\pm$0.8 & 2.6$\pm$0.1 & 4.1$\pm$0.1 & 86.7$\pm$1.7 & 98.4$\pm$0.5 & 91.6$\pm$0.8 & 99.0$\pm$0.3 \\
    bucket1 & 84.5$\pm$2.4 & 95.0$\pm$0.3 & 48.6$\pm$5.3 & 68.4$\pm$8.0 & 74.9$\pm$2.5 & 86.6$\pm$0.5 & 83.6$\pm$2.0 & 91.3$\pm$0.8 \\
    cap0 & 96.8$\pm$0.5 & 97.5$\pm$0.1 & 82.0$\pm$2.8 & 84.2$\pm$0.7 & 91.5$\pm$0.7 & 94.2$\pm$0.2 & 93.8$\pm$0.7 & 95.9$\pm$0.2 \\
    cap3 & 95.6$\pm$3.0 & 97.4$\pm$0.0 & 59.5$\pm$7.0 & 45.6$\pm$1.2 & 86.4$\pm$1.5 & 82.6$\pm$0.2 & 90.3$\pm$1.6 & 80.6$\pm$0.2 \\
    cap4 & 94.4$\pm$2.1 & 99.2$\pm$0.2 & 57.1$\pm$3.2 & 74.1$\pm$3.5 & 92.5$\pm$1.1 & 97.9$\pm$1.3 & 95.2$\pm$1.2 & 98.5$\pm$0.9 \\
    cap5 & 97.6$\pm$0.2 & 98.2$\pm$0.2 & 77.4$\pm$3.1 & 84.5$\pm$0.4 & 89.7$\pm$2.8 & 91.3$\pm$0.9 & 93.4$\pm$2.2 & 95.3$\pm$0.3 \\
    cup0 & 89.1$\pm$0.3 & 95.5$\pm$0.6 & 54.9$\pm$2.5 & 66.9$\pm$4.7 & 88.4$\pm$1.1 & 97.9$\pm$1.8 & 90.8$\pm$0.6 & 98.3$\pm$1.5 \\
    cup1 & 77.5$\pm$4.0 & 95.3$\pm$0.3 & 38.1$\pm$4.5 & 72.1$\pm$0.4 & 85.2$\pm$2.5 & 94.8$\pm$0.0 & 86.9$\pm$1.0 & 95.6$\pm$0.3 \\
    eraser0 & 80.2$\pm$3.7 & 95.8$\pm$0.3 & 48.7$\pm$4.0 & 77.8$\pm$3.8 & 85.9$\pm$2.2 & 99.5$\pm$0.8 & 87.5$\pm$2.6 & 99.5$\pm$0.9 \\
    headset0 & 94.0$\pm$1.1 & 96.0$\pm$0.6 & 67.6$\pm$3.0 & 70.8$\pm$1.7 & 99.4$\pm$0.7 & 99.7$\pm$0.3 & 99.4$\pm$0.7 & 99.7$\pm$0.2 \\
    headset1 & 64.0$\pm$3.9 & 96.7$\pm$0.6 & 7.3$\pm$4.2 & 79.3$\pm$1.2 & 56.8$\pm$5.6 & 100.0$\pm$0.0 & 61.4$\pm$4.9 & 100.0$\pm$0.0 \\
    helmet0 & 91.0$\pm$1.1 & 95.2$\pm$0.9 & 62.7$\pm$2.2 & 75.3$\pm$3.5 & 75.5$\pm$4.2 & 82.8$\pm$0.6 & 85.0$\pm$2.8 & 90.6$\pm$0.2 \\
    helmet1 & 51.2$\pm$1.1 & 97.3$\pm$0.7 & 1.5$\pm$0.1 & 69.6$\pm$3.4 & 42.9$\pm$2.2 & 100.0$\pm$0.0 & 49.8$\pm$2.2 & 100.0$\pm$0.0 \\
    helmet2 & 96.1$\pm$0.8 & 97.7$\pm$0.6 & 63.9$\pm$0.3 & 70.5$\pm$4.9 & 88.3$\pm$0.8 & 93.2$\pm$1.6 & 94.1$\pm$0.3 & 96.2$\pm$0.8 \\
    helmet3 & 53.0$\pm$2.3 & 86.7$\pm$3.8 & 1.5$\pm$0.1 & 41.5$\pm$10.2 & 49.8$\pm$3.3 & 81.1$\pm$5.2 & 61.8$\pm$2.1 & 89.9$\pm$2.4 \\
    jar0 & 84.0$\pm$5.4 & 95.6$\pm$2.8 & 36.8$\pm$22.1 & 69.8$\pm$7.5 & 91.6$\pm$3.6 & 98.9$\pm$0.7 & 90.7$\pm$7.1 & 99.0$\pm$0.6 \\
    microphone0 & 90.4$\pm$1.3 & 96.2$\pm$1.1 & 62.0$\pm$2.7 & 71.5$\pm$3.1 & 97.8$\pm$1.2 & 99.7$\pm$0.5 & 98.0$\pm$1.0 & 99.7$\pm$0.6 \\
    shelf0 & 60.5$\pm$2.5 & 87.4$\pm$1.0 & 2.8$\pm$0.3 & 44.3$\pm$5.8 & 48.4$\pm$0.8 & 69.9$\pm$3.0 & 63.6$\pm$0.7 & 81.9$\pm$1.4 \\
    tap0 & 79.6$\pm$10.2 & 91.8$\pm$1.4 & 33.8$\pm$13.2 & 58.5$\pm$2.0 & 79.8$\pm$10.2 & 89.4$\pm$2.1 & 85.9$\pm$7.3 & 93.8$\pm$0.8 \\
    tap1 & 79.0$\pm$5.2 & 92.4$\pm$1.1 & 30.0$\pm$2.4 & 51.8$\pm$5.3 & 84.4$\pm$2.7 & 89.8$\pm$4.9 & 87.5$\pm$2.4 & 92.8$\pm$3.4 \\
    vase0 & 98.5$\pm$0.2 & 99.0$\pm$0.1 & 71.8$\pm$0.8 & 76.3$\pm$1.1 & 96.0$\pm$0.5 & 95.4$\pm$0.7 & 94.9$\pm$1.0 & 93.7$\pm$1.6 \\
    vase1 & 77.2$\pm$2.2 & 89.1$\pm$5.1 & 31.6$\pm$6.5 & 43.0$\pm$10.4 & 68.7$\pm$1.1 & 73.7$\pm$5.4 & 74.1$\pm$1.5 & 79.0$\pm$4.0 \\
    vase2 & 79.1$\pm$1.7 & 99.6$\pm$0.2 & 8.0$\pm$3.6 & 81.8$\pm$4.7 & 69.7$\pm$4.7 & 100.0$\pm$0.0 & 65.7$\pm$5.3 & 100.0$\pm$0.0 \\
    vase3 & 90.1$\pm$0.9 & 94.5$\pm$0.8 & 23.4$\pm$3.8 & 40.3$\pm$7.9 & 82.0$\pm$1.0 & 84.2$\pm$0.8 & 89.4$\pm$0.2 & 91.6$\pm$0.6 \\
    vase4 & 97.2$\pm$0.3 & 97.7$\pm$0.4 & 69.9$\pm$15.9 & 82.2$\pm$0.3 & 79.3$\pm$1.1 & 81.6$\pm$3.0 & 87.4$\pm$2.4 & 90.2$\pm$1.5 \\
    vase5 & 63.7$\pm$7.7 & 97.5$\pm$0.3 & 8.4$\pm$6.8 & 68.8$\pm$8.8 & 66.2$\pm$10.4 & 95.1$\pm$4.3 & 65.8$\pm$8.1 & 92.5$\pm$9.4 \\
    vase7 & 94.8$\pm$4.8 & 99.8$\pm$0.1 & 67.8$\pm$13.0 & 89.4$\pm$0.3 & 94.1$\pm$2.3 & 100.0$\pm$0.0 & 94.6$\pm$2.4 & 100.0$\pm$0.0 \\
    vase8 & 92.8$\pm$2.2 & 98.0$\pm$0.1 & 66.6$\pm$3.7 & 80.4$\pm$3.0 & 79.1$\pm$2.0 & 88.5$\pm$0.8 & 89.1$\pm$1.2 & 93.3$\pm$0.3 \\
    vase9 & 96.9$\pm$1.4 & 98.2$\pm$0.1 & 74.3$\pm$6.6 & 84.3$\pm$0.9 & 75.4$\pm$3.2 & 87.5$\pm$2.6 & 87.4$\pm$2.0 & 93.3$\pm$1.4 \\
    \midrule
    mean & 81.9$\pm$1.0 & 95.4$\pm$0.4 & 40.5$\pm$2.2 & 67.1$\pm$0.7 & 79.5$\pm$0.4 & 92.8$\pm$0.4 & 83.7$\pm$0.6 & 95.1$\pm$0.4 \\
    \bottomrule
  \end{tabular}
\end{table*}

\section{Qualitative Results}
\label{supp:qualitative}
\begin{figure*}[t]
  \centering
  \includegraphics[width=\textwidth]{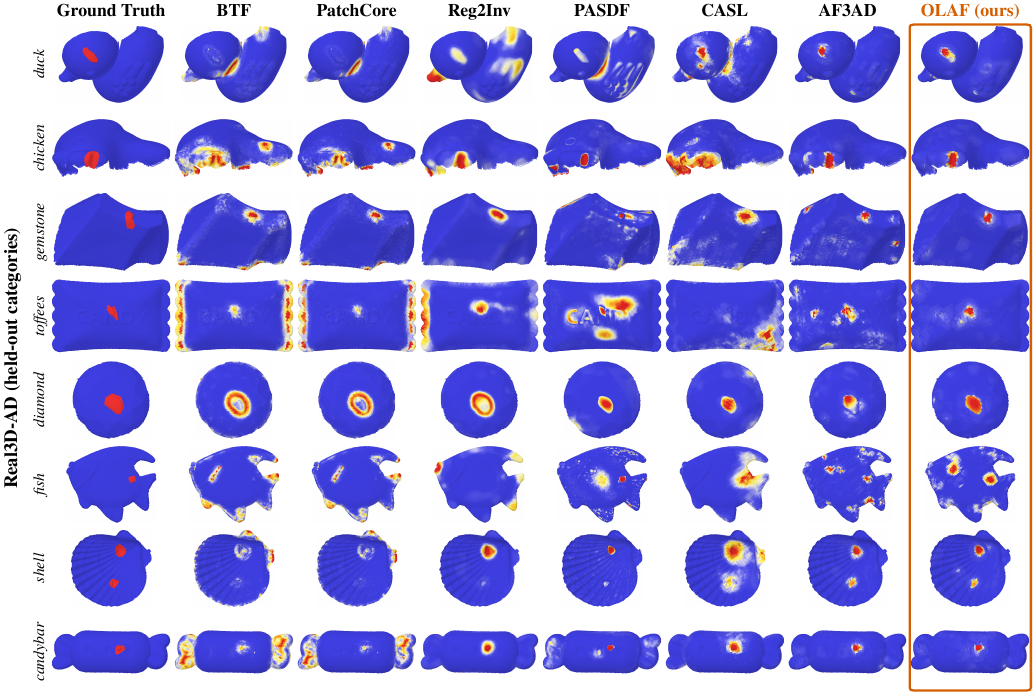}
  \caption{\textbf{Anomaly score maps on the eight held-out Real3D-AD categories.} One selected test sample per category; red: high score. Columns: a representative subset of methods with public code, and OLAF.}
  \label{fig:supp_r3d_show}
\end{figure*}

\begin{figure*}[t]
  \centering
  \includegraphics[width=\textwidth]{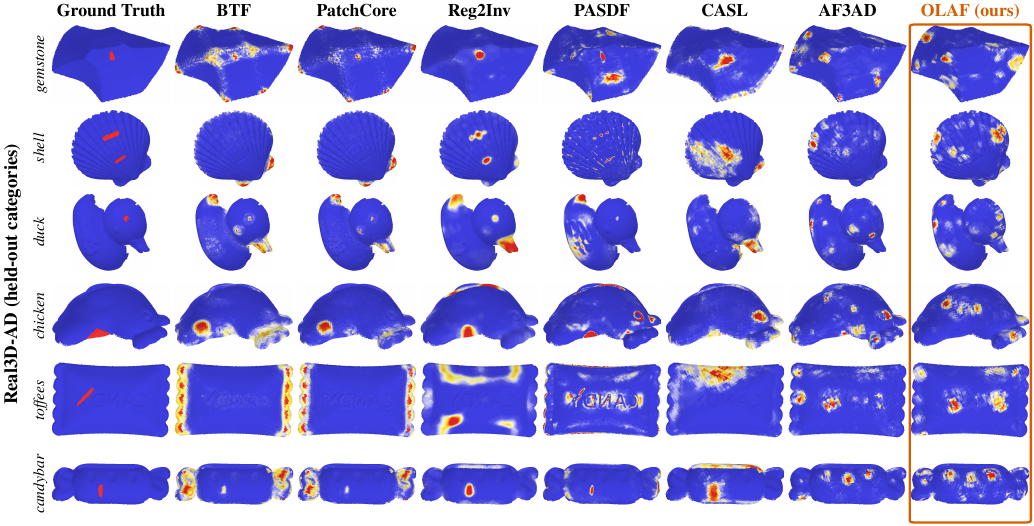}
  \caption{\textbf{Failure cases on held-out Real3D-AD categories.} Test samples on which OLAF misses the defect or also scores normal regions high; same columns as Fig.~\ref{fig:supp_r3d_show}.}
  \label{fig:supp_r3d_fail}
\end{figure*}

\begin{figure*}[t]
  \centering
  \includegraphics[width=\textwidth]{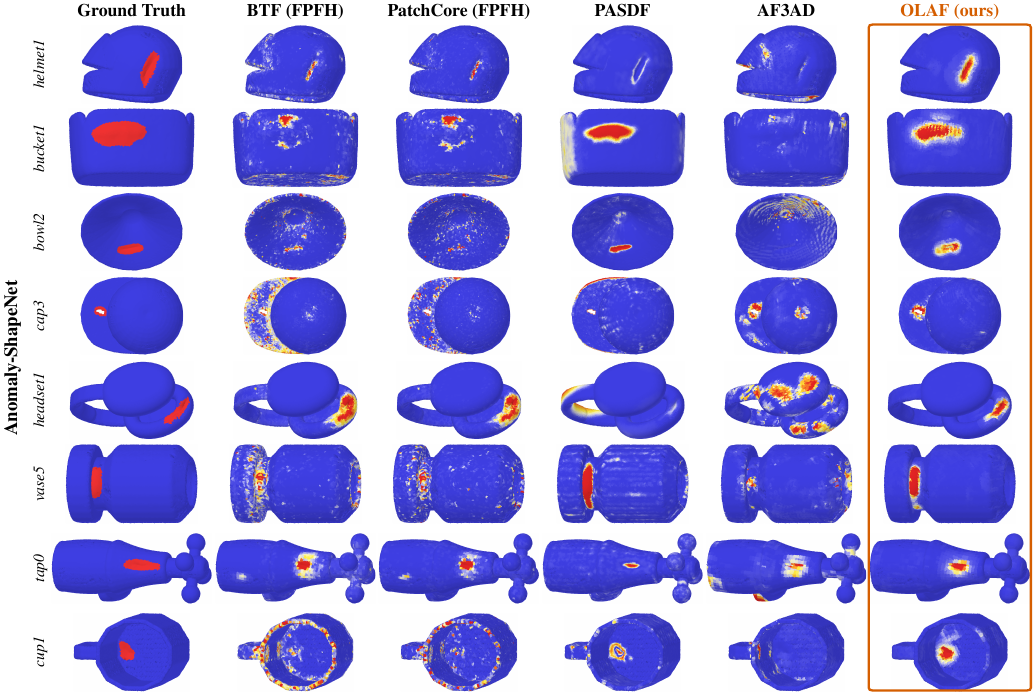}
  \caption{\textbf{Anomaly score maps on Anomaly-ShapeNet.} One selected test sample per category; red: high score.}
  \label{fig:supp_asn_show}
\end{figure*}

\begin{figure*}[t]
  \centering
  \includegraphics[width=\textwidth]{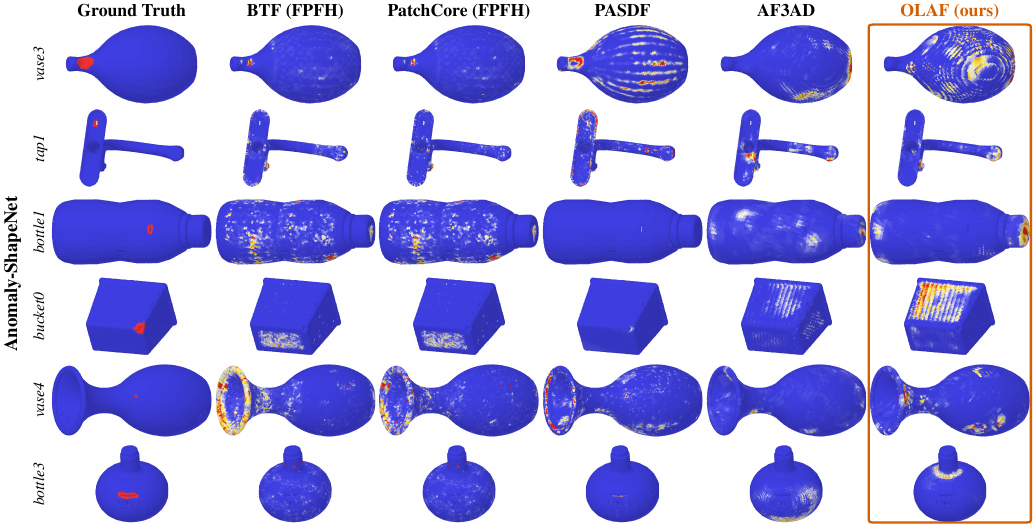}
  \caption{\textbf{Failure cases on Anomaly-ShapeNet.} Test samples on which OLAF misses the defect or also scores normal regions high; same columns as Fig.~\ref{fig:supp_asn_show}.}
  \label{fig:supp_asn_fail}
\end{figure*}

Figs.~\ref{fig:supp_r3d_show} and~\ref{fig:supp_asn_show} compare anomaly score maps from OLAF and methods with public code on the held-out Real3D-AD categories and on Anomaly-ShapeNet.
Figs.~\ref{fig:supp_r3d_fail} and~\ref{fig:supp_asn_fail} illustrate OLAF's failure cases.

\section{Formal Definitions and Implementation Details}
\label{supp:formal}
This section details the synthesis procedure and explains how we compute competence and the PHT diagnostics used in the main paper.
The diagnostics characterize the detector's behavior on synthetic training samples. Their scope is limited to synthetic anomalies.

\subsection{Synthesis}
\label{supp:synth}

Let $\mathcal P=\{\mathbf p_i\}_{i=1}^{M}$ be a normal training cloud with normal $\mathbf n_i$ at each point $\mathbf p_i$.
A policy samples the count $N$ and, for each defect, its magnitude, radius, preset and center segment.
With $\xi$ denoting the remaining synthesis randomness, we write
\begin{equation}
\theta\sim\pi_t,\qquad
\hat{\mathcal P}=\mathcal S(\mathcal P;\theta,\xi).
\end{equation}
We define the offset target $\mathbf o_i$ and the set $\mathcal I$ of displaced points used by the per-sample diagnostics as follows.
\begin{equation}
\mathbf o_i=\hat{\mathbf p}_i-\mathbf p_i,\qquad
\mathcal I=\{\hat{\mathbf p}_i\in\hat{\mathcal P}:\|\mathbf o_i\|_2>10^{-8}\}.
\label{eq:supp_displaced}
\end{equation}
The \emph{support region} consists of the points passed to the deformation routine.
A point in that region can remain unchanged, for example because its falloff weight is zero.
Competence uses $\mathcal I$ to identify displaced points.

\paragraph{Defaults and placement.}

Table~\ref{tab:factors} lists the experimental defaults, which differ from the fallback arguments of the standalone synthesis library.
For AF3AD, the base magnitude and radius are independent scaled Beta draws,
\begin{equation}
\begin{split}
B&=0.06+(0.125-0.06)X_B,\\
R&=0.03+(0.25-0.03)X_R,
\end{split}
\end{equation}
where $X_B,X_R\sim\mathrm{Beta}(2,2)$ independently.
By default, we generate one defect ($N=1$) per sample and draw its preset uniformly from the eleven presets.
The micro-dimple and directional-drag presets multiply the sampled magnitude by $0.25$ and $0.17$, respectively.
The micro-dimple field creates several local dimples within the selected region.
For this preset, the deformation routine sets the radius to $0.2$ times the region's diameter, measured as the diagonal of its bounding box.
Thus, $R$ in Table~\ref{tab:factors} denotes the base radius draw, and its use depends on the preset.

We partition the normal cloud into segments with approximately equal numbers of points and request 64 segments in the offset-prediction configuration.
Each center is a point in its segment.
For a precomputed segment, the center is the point nearest the segment centroid.
If a per-sample augmentation removes points, the centroid is computed from the points that remain, and a segment left with fewer than 16 points is not used.
For a sample with multiple defects, we sample the center segments uniformly from the available segments without replacement.
Deformation supports can overlap even when their centers lie in distinct segments.
Under a location policy, we rank segments by their covariance-based planarity, draw one of three groups (flat, middle, or curved), and sample uniformly from the available segments in that group.

\paragraph{AF3AD deformation.}

\predisplaypenalty=0 %
Defects are applied one after another. Let $\mathbf p_i^{(0)}=\mathbf p_i$ and let $\mathbf p_i^{(n)}$ be the coordinates after the $n$-th defect, so that $\hat{\mathbf p}_i=\mathbf p_i^{(N)}$.
For the $n$-th defect, with preset $k$, let $U$ be the local PCA frame at center $\mathbf m$ and let $(r_u,r_v,r_n)$ be the preset's axis scales.
We deform points in the selected support as follows; all other points keep their coordinates.
\begin{equation}
\begin{split}
\mathbf p_i^{(n)}&=\mathbf p_i^{(n-1)}+
\alpha B\,\kappa_k(t_i)\,\gamma_k(\mathbf p_i^{(n-1)})\,\mathbf d_k(\mathbf p_i^{(n-1)}),\\
t_i&=\|D^{-1}U^{\top}(\mathbf p_i^{(n-1)}-\mathbf m)\|_2,\\
D&=R\,\mathrm{diag}(r_u,r_v,r_n).
\end{split}
\label{eq:supp_deformation}
\end{equation}
The preset specifies the falloff kernel $\kappa_k$, a normal or tangent direction $\mathbf d_k$, and how the sign $\alpha$ is chosen.
The ripple preset samples $\alpha$.
The gate $\gamma_k$ equals one for a two-sided preset.
For other presets, it is determined by either normal alignment or a global half-space.

In the reported offset-prediction runs, the selected segment serves as the deformation support.

\paragraph{Norm-AS.}

Each defect acts on one selected segment $\Omega$.
Let $d_i=\|\mathbf p_i-\mathbf m\|_2$ and $v_i=1-d_i/\max_{j\in\Omega}d_j$.
The weight $w_i$ and the deformed point $\hat{\mathbf p}_i$ are given by
\begin{equation}
\begin{split}
w_i&=\frac{v_i-\min_{j\in\Omega}v_j}
{\max_{j\in\Omega}v_j-\min_{j\in\Omega}v_j},\\
\hat{\mathbf p}_i&=\mathbf p_i+\alpha\beta w_i|\mathbf n_i|,
\qquad i\in\Omega.
\end{split}
\end{equation}
Following PO3AD's public implementation, we take the absolute value of each component of $\mathbf n_i$.
We sample the sign $\alpha$ uniformly from $\{-1,+1\}$ and, by default, sample the magnitude $\beta$ uniformly from $[0.06,0.12]$.
On a non-degenerate segment, $v_i$ already ranges from zero at the farthest point to one at the center, which belongs to $\Omega$.
When applying multiple defects, we assign each defect its own segment, magnitude, and sign.
Norm-AS has no separate radius or preset-type parameter.

\subsection{Competence in the Implementation}
\label{supp:competence}

Eq.~\ref{eq:competence} is the rank-based AUROC
\begin{equation}
\begin{split}
c&=\frac{1}{|\mathcal I|\,|\hat{\mathcal P}\setminus\mathcal I|}
\sum_{\mathbf p\in\mathcal I}\ \sum_{\mathbf p'\in\hat{\mathcal P}\setminus\mathcal I}h\big(a(\mathbf p),a(\mathbf p')\big),\\
h(x,y)&=\begin{cases}1,&x>y,\\ \tfrac12,&x=y,\\0,&x<y.\end{cases}
\end{split}
\end{equation}
Using average ranks gives half credit for ties.
The per-sample logger retains every displaced point and draws a uniform random subset of the untouched points.
The subset size targets about 4000 points in total, with at least 256 untouched points when that many are available; a sample with fewer keeps all of them.
For fixed scores and a nonempty subset, uniform sampling of the untouched points gives an unbiased estimate of the full per-sample AUROC.
Empty sample slices are skipped.
A sample with no displaced points, or no untouched points, has undefined AUROC and is omitted from competence averages rather than assigned chance competence.

For feedback, the implementation instead samples up to 20,000 points uniformly without replacement from the whole batch and computes a pooled AUROC.
The batch routine labels a point positive if $\|\mathbf o_i\|_2>10^{-6}$, the default threshold for synthesis strength statistics.
The per-sample logger uses a threshold of $10^{-8}$.
Both thresholds define labels from displacement magnitudes.
The pooled statistic computes a single batch AUROC using both within-cloud and cross-cloud point pairs.
Its EMA is
\begin{equation}
\hat c_t=0.98\hat c_{t-1}+0.02c_t^{\mathrm b}.
\end{equation}
The first finite batch AUROC initializes the EMA.
The batch AUROC routine excludes non-finite scores and then checks for both classes among the sampled points that remain.
If those points are empty or belong to only one class, the batch AUROC is undefined and the EMA retains its previous state.
No zero or chance value is inserted for a missing observation.

AUROC is invariant to a strictly increasing transformation of the scores.
This makes AUROC independent of score units.
Changing synthesis magnitude or radius can still change competence by altering the detector's inputs and the resulting score ordering.

\subsection{PHT Definitions}
\label{supp:hpt}
\paragraph{Groups and windows.}

In the diagnostic runs, we sample settings for every factor at random.
We draw $N$ uniformly from $\{1,2,3\}$.
For AF3AD, 10\% of the training samples come from the preset-free generator.
We log one record per training sample containing its synthesis settings and competence.
For each category, we pool the valid records from both seeds to compute the heterogeneity spreads, the category profiles, and the transfer comparison.
Only the seed gap of the predictability diagnostic keeps the seeds separate.
We construct the AF3AD factor curves using only samples generated from presets.

We assign each record to one group per factor.
We group records by the first recorded preset for type and by the total number of defects for count.
For severity, we group records by the quartile of the first defect's $B$ or $R$, treating the two parameters separately.
Within each preset and category, we rank $B$ and $R$ separately using records from both seeds and all logged epochs, assigning average ranks to ties.
We normalize each rank by the number of records in its group and divide the result into quartiles at $0.25$, $0.5$, and $0.75$; a value exactly at a cutoff falls in the lower quartile.
We compute the ranks once, before selecting any epoch window, so quartile assignments are consistent across windows.
Records with the same quartile label are then pooled across presets.

We group records into location terciles using the planarity statistic of the displaced points, $\lambda_1/(\lambda_1+\lambda_2+\lambda_3)$, where $\lambda_1\leq\lambda_2\leq\lambda_3$ are the eigenvalues of their covariance matrix.
The covariance is computed from the original coordinates of these points, before deformation, and a sample with several defects pools the displaced points of all its defects.
The diagnostic assigns a group based on the geometry of the displaced points, whereas the location policy samples the center segment from a group defined by segment planarity.
We treat the statistic as undefined when there are fewer than eight displaced points or when their total variance is zero, and omit those records from the location curve.
We compute the tercile boundaries once per category using its valid preset records.

For a sample with several defects, the first defect supplies the type and severity labels, while competence is computed over all displaced points of the sample.
The curves therefore summarize sample-level competence within each group, limiting interpretation to associations at the sample level.

For Norm-AS, we define severity groups using fixed $\beta$ cutoffs of $0.075$, $0.09$, and $0.105$.
We use only single-defect samples for the severity and location curves and all samples for the count curve.
For each category, we compute the location tercile boundaries using single-defect records from epochs after epoch 100, pooling both seeds.

We compute mean competence for each group over two windows of the diagnostic training runs.
For the 250-epoch offset-prediction runs, the middle and end windows span epochs 101--150 and 201--250, respectively.
For the 201-epoch CASL runs, the corresponding windows span epochs 81--120 and 161--201.

\paragraph{Heterogeneity.}
In the definitions below, mean competence is expressed in percent, so spreads, gaps, and thresholds are in percentage points, as in the main text.

Let $\bar c_{f,\ell}^{(a)}(\mathcal W)$ denote the mean competence for setting $\ell$ of factor $f$ in category $a$, computed by pooling the valid records from both seeds within window $\mathcal W$.
Define
\begin{equation}
H_f^{(a)}(\mathcal W)=
\max_\ell\bar c_{f,\ell}^{(a)}(\mathcal W)
-\min_\ell\bar c_{f,\ell}^{(a)}(\mathcal W).
\end{equation}
A factor is heterogeneous within a category if its spread in the end window exceeds 5 points and is at least half its spread in the middle window.
For Norm-AS, the spread in the end window must strictly exceed half the spread in the middle window.

\paragraph{Predictability.}

A factor is predictable if its competence patterns satisfy both the seed agreement and category agreement criteria.

\emph{Seed agreement.} Let $\mathcal L_f$ be the set of settings for factor $f$, and let $s$ and $s'$ be the two seeds used for category $a$.
We compute the seed gap by averaging the absolute differences in end-window mean competence across settings.
\begin{equation}
D_f^{(a)}=\frac{1}{|\mathcal L_f|}\sum_{\ell\in\mathcal L_f}
|\bar c_{f,\ell}^{(a,s)}-\bar c_{f,\ell}^{(a,s')}|.
\end{equation}
The seed agreement criterion is met if $D_f^{(a)}<1$ point for every development category.
The average $D_f^{(a)}$ can fall below 1 point even if the gap for an individual setting exceeds 1 point.
This average over settings is the quantity the main text describes as a difference across seeds of less than 1 point on average.

\emph{Category agreement.} For type, we require a Spearman correlation of at least $0.8$ between the end-window preset profiles of every pair of categories.
For the other factors, we compare the shapes of the end-window profiles after centering each profile by subtracting its mean across settings.
\begin{equation}
\tilde c_{f,\ell}^{(a)}=\bar c_{f,\ell}^{(a)}
-\frac{1}{|\mathcal L_f|}\sum_{j\in\mathcal L_f}\bar c_{f,j}^{(a)}.
\end{equation}
Centering removes differences in mean competence across categories and preserves each setting's deviation from its category mean.
Category agreement requires $\max_\ell|\tilde c_{f,\ell}^{(a)}-\tilde c_{f,\ell}^{(b)}|<5$ points for every pair of categories $(a,b)$.
Thus, the absolute difference between the centered profiles must be less than 5 points at every setting.

\paragraph{Transfer and aggregation.}
In category $a$, let $\bar c_{\mathrm{rf}}^{(a)}$ and $\bar c_{\mathrm{preset}}^{(a)}$ denote the end-window mean competence for preset-free and preset samples, respectively.
The AF3AD transfer condition is
\begin{equation}
|\bar c_{\mathrm{rf}}^{(a)}-\bar c_{\mathrm{preset}}^{(a)}|<5\ \text{points}
\end{equation}
on every development category.
We compare the two generators once per category, pooling samples across factor settings.
All factors share the resulting transfer verdict.
The main text's statement that every AF3AD factor passes the synthetic transfer check refers to this single generator-level verdict.
Because training includes samples from both generators, the check measures agreement in mean competence between two synthetic distributions seen during training.
Norm-AS has no corresponding check.

The four development categories are seahorse, car, airplane and starfish.
For AF3AD, we require heterogeneity, seed agreement, and transfer to hold in all four categories.
Category agreement must hold for every pair.
For Norm-AS, we require heterogeneity in at least three of the four categories and predictability across all four.
The alternative AF3AD aggregation in Table~\ref{tab:robust} requires each per-category condition (heterogeneity, seed agreement, and transfer) to hold in at least three of the four categories, and category agreement to hold for every pair within some three-category subset.
The conditions are checked separately, so they need not be met by the same three categories.
Both aggregation rules yield the same policies at the reported thresholds.
Table~\ref{tab:hpt} reports the range of competence spreads across categories and the largest mean seed gap across categories.
For category agreement, it reports the smallest pairwise Spearman correlation for type or the largest pairwise centered-profile difference for the other factors.
For AF3AD with offset prediction, the summaries use every fourth logged record of each run, taken within each category and seed before pooling, and the robustness calculations use the full logs.
We use the full logs for both calculations for CASL and Norm-AS.
The same statistical definitions apply throughout.

\subsection{Detector Implementations}
\label{supp:detectors}

\paragraph{Training and evaluation setup.}
In the main offset-prediction configuration, we train SpUNet18 for 250 nominal epochs with 512 data repeats per epoch, for a total of 128,000 effective epochs.
We use a batch size of 32 and a learning rate of $10^{-3}$.
The configuration uses AdamW, a cosine learning-rate schedule with 13 nominal warm-up epochs, and a voxel size of $0.03$ for both training and evaluation.
The synthesis configuration uses 64 segments and segment-based support.
For the shorter training budget, we reduce the number of data repeats per epoch from 512 to 64, yielding 16,000 effective epochs.
We retain 250 nominal epochs and the 13 nominal warm-up epochs, so the warm-up spans 832 effective epochs instead of 6,656.
We evaluate MinkUNet34C at 128,000 and 250,000 effective epochs and report the results for each budget separately in Table~\ref{tab:feedback}.
The 128,000-effective-epoch comparison matches the main SpUNet18 training budget.

For CASL's diagnostic and feedback runs, we train for 201 nominal epochs with 100 data repeats per epoch, a batch size of 8, and a learning rate of $10^{-3}$.
We use CASL's Adam optimizer and learning-rate schedule.
The shared pipeline retains CASL's classification loss and point-score definition.
We conduct CASL's diagnostic and feedback runs in the shared pipeline.
For the OLAF comparison described below, we use CASL's released code and follow its original evaluation protocol.

\paragraph{Offset prediction.}

For a batch containing $K$ points, the PO3AD/AF3AD loss used here is
\begin{equation}
\begin{split}
\mathcal L&=\frac1K\sum_i
\bigl(\|\hat{\mathbf o}_i-\mathbf o_i\|_1-q_i\bigr),\\
q_i&=\frac{\langle\hat{\mathbf o}_i,\mathbf o_i\rangle}
{(\|\hat{\mathbf o}_i\|_2+\epsilon)
 (\|\mathbf o_i\|_2+\epsilon)},\quad \epsilon=10^{-8}.
\end{split}
\end{equation}
For untouched points, the target offset is zero, so the cosine term vanishes and the $L_1$ term penalizes nonzero predicted offsets.
The anomaly score for point $i$ is $\|\hat{\mathbf o}_i\|_1$.
We use SpUNet18 as the main backbone and MinkUNet34C as the larger backbone.
Both use the same offset-prediction task and compare the same synthesis policies.
Their parameter counts and effective-epoch budgets are given in Sec.~\ref{sec:instantiation}.
One effective epoch corresponds to one pass over the category's normal training clouds.
We use effective epochs to compare training budgets across configurations that use different numbers of data repeats per nominal epoch.

\paragraph{CASL.}

For the second detector, we fine-tune CASL's pre-trained encoder for binary point classification using cross-entropy.
The implementation first checks whether any point in the cloud has a displacement magnitude greater than $10^{-6}$.
If so, the positive class includes the points displaced by more than the same $10^{-6}$ threshold and the points in the selected deformation support.
Otherwise, all points are labeled normal.
Competence labels are based solely on actual displacement.

Given class probabilities $p_0$ and $p_1$, the point score is $\log(p_1+10^{-8})-\log p_0$.
For numerical stability, the code evaluates it from the log-softmax outputs with a log-sum-exp of $\log p_1$ and $\log 10^{-8}$, which includes the $10^{-8}$ term exactly.
Before storing the scores, the training harness adds a fixed constant to make them nonnegative.
This shift preserves the score rankings and hence competence.
The offset detector uses scores from the training forward pass for its diagnostics.
For CASL, we score synthetic training batches in evaluation mode, with batch normalization using its running statistics and dropout disabled.
Model parameters and batch-normalization state remain fixed during these passes.
The probe scores are then supplied to the same rank-based diagnostic and controller routines.

For object-level evaluation, we sum all point scores for offset prediction and average the highest 10\% of point scores for CASL, following the evaluation protocols in the main paper.
PHT uses only point-level competence, and policy selection uses P-AUROC.
We use the shared training pipeline for CASL's diagnostic and feedback experiments.
For the comparison with published CASL results, we use CASL's released training and evaluation code with OLAF as the synthesizer.

\section{Policies and Selection}
\label{supp:treatments}
\label{supp:selection}

\paragraph{Severity and count.}

Under default sampling, the synthesizer samples from its original distributions throughout training (Table~\ref{tab:factors}).
The static arm fixes $(N,B,R)$ throughout training.
Its reference setting uses $N=1$ and sets $B$ and $R$ to the means of their default distributions.
The linear-decay arm follows default sampling during warm-up and then decreases the normalized severity $u_t$ linearly from $0.5$ in the first epoch after warm-up to $0$ in the final epoch.
It sets $u_t$ once per epoch, whereas the coupled arm updates $\hat c_t$, and hence $u_t$, after every batch.
The coupled arm sets $u_t=1-\hat c_t$, where $\hat c_t$ is the exponential moving average of training-batch competence with momentum $0.98$.
Both arms map $u_t$ to magnitude and radius using the same affine transformations.
\begin{equation}
\begin{aligned}
B_t&=B_{\min}+(B_{\max}-B_{\min})u_t,\\
R_t&=R_{\min}+(R_{\max}-R_{\min})u_t.
\end{aligned}
\end{equation}

The original coupled and decay arms also vary count, with $\mathbb E[N_t]=1+3u_t$.
We round the real-valued count up with probability equal to its fractional part and down otherwise, so the expected rounded count equals the original value.
The severity-only arm fixes $N=1$, and the count-only arm draws $B$ and $R$ from their default distributions.
The fixed-count arm sets $N=3$ and also draws $B$ and $R$ from their default distributions.
These arms let us examine separately the effects of changing severity and increasing the amount of synthetic supervision through a larger count.
In the 250-epoch experiments, synthesis follows default sampling during warm-up.
Epochs are numbered from one.
Severity schedules and controllers take effect at the start of epoch 13, after 12 completed warm-up epochs, approximately $5\,\%$ of the way through training.
Each proposal applies to the entire training batch.
The Norm-AS controller changes its magnitude $\beta$ and count only, since this synthesizer has no radius parameter.

\paragraph{Replay and other feedback controls.}

The severity replay uses the per-epoch $(N_t,B_t,R_t)$ trajectory averaged across completed controller runs of the same category and training configuration.
Each controller run logs one $(N_t,B_t,R_t)$ per epoch, the values applied to the last batch of that epoch, with $N_t$ the realized integer count after stochastic rounding.
Because the severity changes slowly within an epoch, this value is close to the epoch average.
The replay averages these logged values across seeds.
At each epoch, the replay applies the averaged parameters to every batch and stochastically rounds the averaged count.
We construct each replay schedule from the same set of controller seeds used in the paired comparison, including the controller run for the seed being replayed.
The main seahorse replay averages trajectories from 20 controller seeds.
The replay for the 16,000-effective-epoch experiment averages trajectories from its six controller seeds.
This retrospective control tests whether a fixed schedule estimated from the controller runs can reproduce their benefit without online feedback.
Additional severity controls reverse the coupling ($u_t=\hat c_t$), restore per-sample Beta variation around the coupled severity, or use proportional-integral regulation toward a fixed competence setpoint.
The proportional-integral controller starts at $u=0.5$ and uses a proportional gain of $1$ and an integral gain of $0.002$ per batch.
It freezes the integral when an update would push the control beyond a bound it has already reached.
All three controls ran on seahorse with six seeds (SpUNet18, 128,000 effective epochs), and none entered the final configuration.
Reversed coupling was the sanity check in the original feedback protocol; the other two were exploratory, with no decision rule.
Reversed coupling lowered P-AUROC by $5.9$ points relative to default sampling, on all six seeds, and was $13.5$ points below the coupled controller on the same seeds.
Per-sample Beta variation raised P-AUROC by $5.5$ points, about $2$ points below the coupled controller.
The proportional-integral controller held the running competence near $0.75$ and matched default sampling ($0.0$ points).

\paragraph{Preset selection.}

The type arms sample uniformly from all eleven presets, exclude only directional drag and sample the remaining ten uniformly, sample uniformly from seven presets, or give greater weight to presets with lower competence.
The seven retained presets are bulge, dent, ridge, trench, flat spot, crater, and ripple.
The excluded presets are shear $u$, shear $v$, the micro-dimple field, and directional drag~\cite{AF3AD}.
The seven-preset candidate was motivated both by training diagnostics and by inspection of the seahorse development anomalies, whose file names identify bulges and sinks.
We used development test labels to select the subset.
We subsequently found that the same seven presets ranked highest in competence in each of the four development categories: in every column of Table~\ref{tab:presetcomp}, each retained preset is above each excluded one.
To assess whether competence alone recovers the selected presets when the subset size is fixed at seven, we apply a label-free rule retrospectively to the offset-prediction diagnostic logs.
For each preset, we average competence over epochs 201--250 within each seed, then give equal weight to both seeds within each category and to the three included categories.
We retain the seven presets with the highest mean competence and break ties by preset index.
With each development category left out in turn, the rule selects the same seven presets as the label-based choice in all four folds (Table~\ref{tab:presetcomp}).
We designed this check post hoc and used the subset size of seven established through label-based selection.
The hard-preset arm fixes weights $w_k\propto\sqrt{1-\bar c_k}$ from the per-preset training AUROC, averaged over the final epochs, of a long seahorse run (approximately 250k effective epochs), with drag explicitly assigned zero weight.
Without this exclusion, a preset remaining near chance would receive a large weight despite not being learned.
At the selection gate, we compare these candidates with uniform preset sampling over all eleven presets.
The selected subset remains fixed throughout training.

\paragraph{Random-seven control.}

A smaller preset set could help regardless of which presets are retained.
We draw one random subset of seven presets using a fixed seed (2027).
The subset contains bulge, dent, ridge, trench, crater, shear~$u$, and directional drag.
All arms use $N=3$ and three seeds (Table~\ref{tab:random7}).
OLAF's seven presets outperform the random subset on every seed, with differences of $5.8\pm1.4$ points on seahorse and $7.6\pm4.0$ points on car.
Relative to using all eleven presets, the random subset changes performance by $+3.1$ points on seahorse and $-1.9$ points on car.
We report this comparison descriptively because it covers one random subset and two development categories.

\paragraph{Interaction of count and type.}

In the $2\times2$ design, we vary the defect count ($N=1$ or $3$) and the preset set (eleven or seven presets).
For each seed, we compute the interaction in P-AUROC as $I=P_{\text{OLAF}}-P_{N=3}-P_{\text{seven}}+P_{\text{default}}$, where $P_{\text{default}}$ is the $N=1$, eleven-preset cell (Table~\ref{tab:interaction}).
On seahorse, $I=+0.3\pm1.1$ points, so the combined gain is close to the sum of the two individual gains.
On car, $I=+3.9\pm2.4$ points.
On airplane and starfish, the standard deviation exceeds the absolute value of the mean.
The interaction estimates vary across categories, so we interpret them separately for each category.

\begin{table}[t]
\centering
\caption{\textbf{Preset competence on development categories} (offset prediction, epochs 201--250, mean of two seeds; \%). The seven retained presets are listed first.}
\label{tab:presetcomp}
\footnotesize
\begin{tabular}{lcccc}
\toprule
Preset & Seahorse & Car & Airplane & Starfish\\
\midrule
Bulge & 92.4 & 89.3 & 89.9 & 92.2\\
Dent & 92.5 & 89.6 & 90.0 & 92.1\\
Ridge & 92.1 & 90.0 & 90.1 & 92.2\\
Trench & 93.4 & 91.9 & 91.9 & 93.7\\
Flat spot & 92.0 & 89.0 & 89.2 & 91.7\\
Crater & 92.6 & 90.1 & 90.4 & 92.5\\
Ripple & 95.2 & 94.1 & 93.6 & 95.2\\
\midrule
Shear $u$ & 86.5 & 79.7 & 79.6 & 84.9\\
Shear $v$ & 89.9 & 83.8 & 83.4 & 89.6\\
Micro-dimple field & 81.5 & 79.6 & 81.1 & 81.6\\
Directional drag & 63.0 & 61.3 & 61.0 & 62.4\\
\bottomrule
\end{tabular}
\end{table}

\begin{table}[t]
\centering
\caption{\textbf{Random-seven control} (P-AUROC, \%, $N=3$, three seeds, mean $\pm$ sample SD). Random seven: bulge, dent, ridge, trench, crater, shear~$u$, drag (seed 2027). Last row: seed-paired difference, in points.}
\label{tab:random7}
\footnotesize
\begin{tabular}{lcc}
\toprule
Presets & Seahorse & Car\\
\midrule
All eleven & $79.9\pm0.9$ & $80.7\pm3.2$\\
Random seven & $83.0\pm1.8$ & $78.8\pm2.3$\\
OLAF's seven & $\mathbf{88.7\pm0.4}$ & $\mathbf{86.5\pm2.4}$\\
\midrule
OLAF $-$ random & $+5.8\pm1.4$ & $+7.6\pm4.0$\\
\bottomrule
\end{tabular}
\end{table}

\begin{table}[t]
\centering
\caption{\textbf{Interaction of count and type}, $I=P_{\text{OLAF}}-P_{N=3}-P_{\text{seven}}+P_{\text{default}}$ (P-AUROC points, three seeds). Descriptive only.}
\label{tab:interaction}
\footnotesize
\begin{tabular}{lcccc}
\toprule
Category & Seed 1 & Seed 2 & Seed 3 & Mean $\pm$ SD\\
\midrule
Seahorse & $+0.80$ & $+0.99$ & $-0.93$ & $+0.29\pm1.06$\\
Car & $+3.91$ & $+6.26$ & $+1.53$ & $+3.90\pm2.37$\\
Airplane & $-2.60$ & $+4.46$ & $-4.45$ & $-0.86\pm4.70$\\
Starfish & $-0.74$ & $+3.03$ & $+3.06$ & $+1.78\pm2.18$\\
\bottomrule
\end{tabular}
\end{table}

\paragraph{Location policies.}

The location experiments compare uniform segment sampling, placement only in the flattest third, a fixed flat-tilted mixture, and a monitor-driven mixture with a shuffled-feedback control.
Under a non-uniform mixture, we first draw a planarity group for each center, then sample a segment uniformly within that group.
Ordered from flat to curved, the three groups contain 22, 21, and 21 of the 64 segments, respectively.
All-flat placement uses $q=(1,0,0)$ from the first epoch.
The fixed-mixture, adaptive, and shuffled-feedback arms use uniform segment sampling during the first $10\,\%$ of training.
After warm-up, all three start at $q^0=(0.5,0.25,0.25)$.
These comparisons isolate the effect of the location policy by holding the count at $N=3$ and using the same seven presets and severity-only decay schedule across arms.
The all-flat arm differs from the mixture arms in when it takes effect as well as in where it places defects, so a comparison with it evaluates the whole policy, including its timing.

Every five epochs, the monitor scores 16 fixed plane-cut views of the normal training prototypes in evaluation mode with gradient computation disabled.
We generate these views using a separate random seed ($7000003$) and use only normal training data for monitoring.
For group $g$, it computes
\begin{equation}
b_g=\frac{p_{95}(\text{normal point scores in group }g)}{\operatorname{median}(\text{all normal point scores})}.
\end{equation}
If the median were zero, $b_g$ would be undefined and the implementation would stop with an error; this did not occur in the reported runs.
We use the measurements at the end of warm-up as the reference values $b_g^{\mathrm{ref}}$.
At each subsequent monitor update, the controller computes the log change $r_g$, the penalty $p_g$, and the updated mixture $\widetilde q_g$ as follows.
\begin{equation}
\begin{aligned}
r_g&=\log(b_g+\epsilon_b)-\log(b_g^{\mathrm{ref}}+\epsilon_b),\\
p_g&=\max(0,r_g-0.05),\\
\widetilde q_g&=\frac{q_g^0\exp(-5p_g)}{\sum_h q_h^0\exp(-5p_h)},
\end{aligned}
\end{equation}

with $\epsilon_b=10^{-6}$, which guards the logarithm and is separate from the $\epsilon$ in the training loss.
The controller then projects $0.8q+0.2\widetilde q$ onto the probability simplex with a lower bound of $0.15$ on each mixture weight.
The new mixture takes effect between epochs.
The shuffled-feedback arm uses the same update rule.
At each update, it randomly permutes the penalties so that each group receives another group's penalty.
Under the predefined monitor gate, we ran the adaptive and shuffled-feedback comparisons only after the shift in normal point scores passed a numerical threshold on both car and airplane.
For one seed, we averaged $\log b_g(\text{all-flat})-\log b_g(\text{uniform})$ over the 45 monitor passes after warm-up, giving $\Delta_g$ per group, and required $\Delta_{\text{flat}}>0.05$ and $\Delta_{\text{flat}}-(\Delta_{\text{middle}}+\Delta_{\text{curved}})/2>0.05$.
Both held on car ($+0.092$ and $+0.259$) and on airplane ($+0.212$ and $+0.357$).
Adoption required a positive mean P-AUROC gain over uniform sampling across the four development categories, a P-AUROC loss of at most one point in each category relative to uniform sampling, and a positive mean P-AUROC gain over shuffled feedback.
The adaptive arm failed to show a positive mean gain over shuffled feedback, so we retained uniform location sampling.

\paragraph{Development gates and the final configuration.}

The four development categories are seahorse, car, airplane and starfish.
PHT selects the policy class from training logs.
We use test labels from the development categories to select the policy settings.
For severity, count and type, we compare final P-AUROC averaged over three seeds on seahorse.
The mean gain over default sampling must exceed $2\sigma$, where $\sigma$ is the sample standard deviation of final P-AUROC across seeds in the default arm.
For this comparison, the seahorse margin is 3.4 percentage points.
To support a feedback claim, the controller must first clear its default-sampling gate and then outperform its replay by the same margin.
The checkpoint, metric and subgroup remain fixed throughout this assessment.
The location controller has the separate rule above, also fixed in advance.

The severity-only schedule failed its own gate and was removed before the final configuration was tested on held-out categories.
OLAF fixes $N=3$, samples uniformly from the seven presets, and keeps default severity and uniform placement.
The final adoption gate applies to the combined OLAF configuration: the recorded rule requires a gain over default sampling of more than the 3.4-point seahorse margin in each of the four development categories.
We applied it to the runs in Table~\ref{tab:rotation}, which partition every training sample anew.
There, OLAF's gains of $15.8$, $8.1$, $6.4$, and $5.7$ points also exceed each category's own $2\sigma$ ($3.4$, $3.5$, $4.0$, and $2.1$ points; Table~\ref{tab:feedback}).
The development rows of Tables~\ref{tab:confirm} and~\ref{tab:olaf_r3d} come from separate runs with the same training budget, in the configuration of the held-out test, which draws from eight partitions stored per training cloud.
We did not use them for selection.
In these runs, OLAF's gains are $17.9$, $6.9$, $3.8$, and $6.3$ points; the airplane gain exceeds the 3.4-point margin but not airplane's $2\sigma$ of $4.0$ points in Table~\ref{tab:feedback}.
In the later rotation analysis (Table~\ref{tab:rotation}), we leave out each development category in turn, select the candidate with the largest mean paired gain across the other three, and report that candidate's gain on the left-out category.
We recorded the rotation rule after selecting OLAF and before conducting the additional seven-preset runs.
The rotation serves as a check on the selected configuration.

\paragraph{Held-out evaluation and failures.}

In the final offset-prediction comparison, we use the prespecified protocol to compare the fixed OLAF configuration with default sampling on the eight held-out Real3D-AD categories and all 40 Anomaly-ShapeNet categories.
We use the same three seeds in both arms.
For each category, we subtract the final P-AUROC under default sampling from that under OLAF for each matched seed and average the three differences.
A benchmark meets the criterion only if the mean of its category-level differences is positive and a one-sided Wilcoxon signed-rank test on those differences yields $p<0.05$.
We apply this criterion separately to each benchmark and report O-AUROC and P-AUPR as secondary metrics.

\section{Equivalence Tests}
\label{supp:equiv}

Under the original feedback rule, the controller and replay match if the absolute difference between their means is less than $2\sigma$.
We estimate $\sigma$ across seeds in the default-sampling arm for the same configuration.
The match rule applies the margin to the observed difference between means.
To assess statistical equivalence at the same margin, we apply the two one-sided tests (TOST) procedure to the seed-paired differences using paired $t$-tests.
We conduct the TOST analyses retrospectively, using the margin and the order of the feedback gates recorded earlier.

For each matched training seed $s$, let $d_s$ denote the difference in P-AUROC between the two arms, in percentage points.
Let $\bar d$ and $s_d$ denote the mean and sample standard deviation of the $n$ paired differences.
Let $\mu_d$ denote the population mean of the paired differences.
For the fixed margin $\delta=2\sigma$, the two null hypotheses are $\mu_d\leq-\delta$ and $\mu_d\geq\delta$.
Equivalence requires rejection of both at $\alpha=0.05$.
Equivalently, the 90\,\% $t$ confidence interval for $\mu_d$
\begin{equation}
\bar d\ \pm\ t_{0.95,n-1}\frac{s_d}{\sqrt n}
\end{equation}
must lie strictly inside $(-\delta,+\delta)$.
The TOST $p$-value is the larger of the two one-sided $p$-values.
The unit of analysis is the matched training seed, with one paired difference per seed.

Table~\ref{tab:feedback} reports the controller-minus-replay differences and their 90\,\% confidence intervals.
For AF3AD with offset prediction on seahorse, the 20-seed interval $[-1.0,+0.4]$ lies within the fixed $\pm3.4$-point margin (TOST $p<0.001$).
The Norm-AS seahorse interval $[-1.1,+1.9]$ also lies within its $\pm3.4$-point margin.
The two seahorse cases meet their equivalence criteria.
For MinkUNet34C at 250k effective epochs, the controller falls short of the prespecified improvement required over replay.
The interval $[-3.2,+2.2]$ extends beyond the equivalence bounds of $-1.0$ and $+1.0$ points, leaving equivalence at that margin inconclusive.
On car, the Norm-AS controller fails the default-sampling gate, which is a prerequisite for a feedback claim.
The prespecified protocol for location set an adoption rule without an equivalence margin.
The monitor-minus-shuffled interval $[-1.6,+0.7]$ extends below the lower bound of an illustrative one-point equivalence margin.
The location controller failed the prespecified adoption rule.

\paragraph{What was and was not fixed in advance.}

The original feedback protocol record specifies the primary metric, final checkpoint, effect-size rule, and order of evaluation.
The factor protocol record specifies the diagnostic thresholds and the policy adoption gate.
Before the corresponding runs, we amended the protocols to document the location controller, the revised configuration, cached segmentation, the held-out testing rule, and the studies of the second synthesizer and detector.
The original predictability rule was rank-based.
We added the centered-profile criterion for factors with few settings when we introduced the Norm-AS study.

We recorded the rotation rule and the short-budget feedback test protocol after the original selection and final comparison, before conducting the corresponding additional runs.
The original configuration and held-out decision remain unchanged.
We added the equivalence tests, diagnostic-threshold robustness checks, and direct summaries of seed variation after specifying the original protocol.
We document implementation fixes and infrastructure changes separately from scientific selection rules.
One correction followed a look at interim test curves.
For OLAF in CASL's released code, the recorded rule labeled every point of the three deformed parts as positive.
OLAF's local defects move only 42 to 46\,\% of these points on average, so training taught the classifier to flag undeformed surface; on car, test P-AUROC fell from $87\,\%$ at epoch 6 to $51\,\%$ at epoch 59.
We redefined the positives as the points OLAF displaces by more than $10^{-6}$, about $5\,\%$ of the points per sample, as with CASL's own synthesis.
Because the correction followed a look at test performance, we treat Table~\ref{tab:casl} as retrospective evidence.
The diagnostic and feedback runs with CASL in the shared pipeline keep the labels of Sec.~\ref{supp:detectors}.
We use ``fixed in advance'' only for rules that the record shows were specified before the runs to which they apply.

\end{document}